%% file: PAPER_ARXIV_default.tex
\documentclass[journal,twoside]{IEEEtran}
\usepackage{cite}
\usepackage{multicol}
\usepackage{multirow}
\usepackage{amsmath,amssymb,amsfonts}
\usepackage{algorithm}
\usepackage{algorithmic}
\usepackage{graphicx}
\usepackage{xcolor}
\definecolor{darkyellow}{HTML}{B8860B}
\usepackage{textcomp}
\usepackage{float}
\usepackage{mathrsfs}
\usepackage{indentfirst}
\usepackage{booktabs}
\usepackage{url}

\usepackage[breaklinks]{hyperref}
\usepackage{bm}

\def\BibTeX{{\rm B\kern-.05em{\sc i\kern-.025em b}\kern-.08em
    T\kern-.1667em\lower.7ex\hbox{E}\kern-.125emX}}

\let\PARstart\IEEEPARstart

\makeatletter
\def\ps@IEEEtitlepagestyle{%
  \def\@oddhead{\parbox{\textwidth}{\centering\scriptsize\sffamily This work has been submitted to the IEEE for possible publication. Copyright may be transferred without notice, after which this version may no longer be accessible.\\[2pt]\hrulefill}}\relax
  \let\@evenhead\@oddhead
  \let\@oddfoot\@empty
  \let\@evenfoot\@empty
}
\makeatother

\begin{document}

\title{Improving and Learning to Guide Heuristics for 2-Edge-Connectivity Augmentation: Efficient, Lightweight, and Generalizable}
\author{
  Kristijan~Verovi\'{c}\textsuperscript{1},
  Adrian~Satja~Kurdija\textsuperscript{2},
  Stjepan~Po\v{z}gaj\textsuperscript{2},
  and~Marin~\v{S}ili\'{c}\textsuperscript{2}\\[1ex]
  \normalsize\textsuperscript{1}Independent Researcher (e-mail: kiki.verovic@gmail.com)\\[0.2ex]
  \normalsize\textsuperscript{2}University of Zagreb Faculty of Electrical Engineering and Computing, 10000 Zagreb, Croatia\\
  \normalsize E-mail: \{adrian.kurdija, stjepan.pozgaj, marin.silic\}@fer.unizg.hr
  \thanks{This work was supported by the Croatian Science Foundation through the project \textit{Neural Combinatorial Optimization for Software Defect Prediction} (IP-2025-02-8486).}%
}

\markboth{Verovi\'{c} \MakeLowercase{\textit{et al.}}: Learning to Guide Heuristics}
{Verovi\'{c} \MakeLowercase{\textit{et al.}}: Learning to Guide Heuristics}

\maketitle

\begin{abstract}
In recent years, improving combinatorial optimization with machine learning has become an active area of research and experimentation.
The 2-Edge-Connectivity Augmentation problem, which asks for a minimum-cost subset of candidate edges to add to a graph so that it becomes 2-edge-connected,
is a fundamental NP-hard problem with important applications in network reliability and infrastructure design.
In this paper, we first improve upon an existing heuristic by integrating structural reductions directly into the solving process while also significantly reducing the time complexity of the reductions.
We then introduce the first machine learning approach for this problem, training a lightweight Graph Neural Network (GNN) on 30-node graphs and using its outputs to guide this improved heuristic toward better edge selections.
On the unweighted instances, our improved and GNN-guided heuristic reduces the average optimality gap by 68--100\% on out-of-distribution instances of varying sizes for which optima are known, 
and shows similarly strong empirical improvements over greedy baselines on graphs with millions of nodes.
Tests on weighted instances using the reduction-based heuristic guided by the GNN have shown comparable qualitative improvements.
We also derive an unsupervised loss function for use in both learning and per-instance optimization, further improving performance.
This combination of learned guidance and an improved algorithm establishes a new state-of-the-art heuristic for the 2-Edge-Connectivity Augmentation problem.
These results confirm the utility of machine learning in combinatorial optimization and motivate its continued application to classical algorithms.
\end{abstract}

\begin{IEEEkeywords}
2-Edge-Connectivity Augmentation, Tree Augmentation Problem, Graph Neural Networks, Neural Combinatorial Optimization, Greedy Heuristics, Machine Learning
\end{IEEEkeywords}

\section{Introduction}

\PARstart{I}{n} the 2-Edge-Connectivity Augmentation problem, one is given a graph and an additional set of augmenting edges.
The problem asks to activate a minimum-cost subset of augmenting edges such that the graph becomes 2-edge-connected---that is, to ensure the graph remains connected even if any single edge fails \cite{eswaran1976augmentation, cai1989minimum, frank1992augmenting}.
This is a classical NP-hard problem, in both its weighted variant, where augmenting edges have arbitrary costs, and its unweighted (uniform-cost) variant \cite{frederickson1981approximation}.

\begin{figure}[!htp]
\centering
\includegraphics[width=0.81\columnwidth]{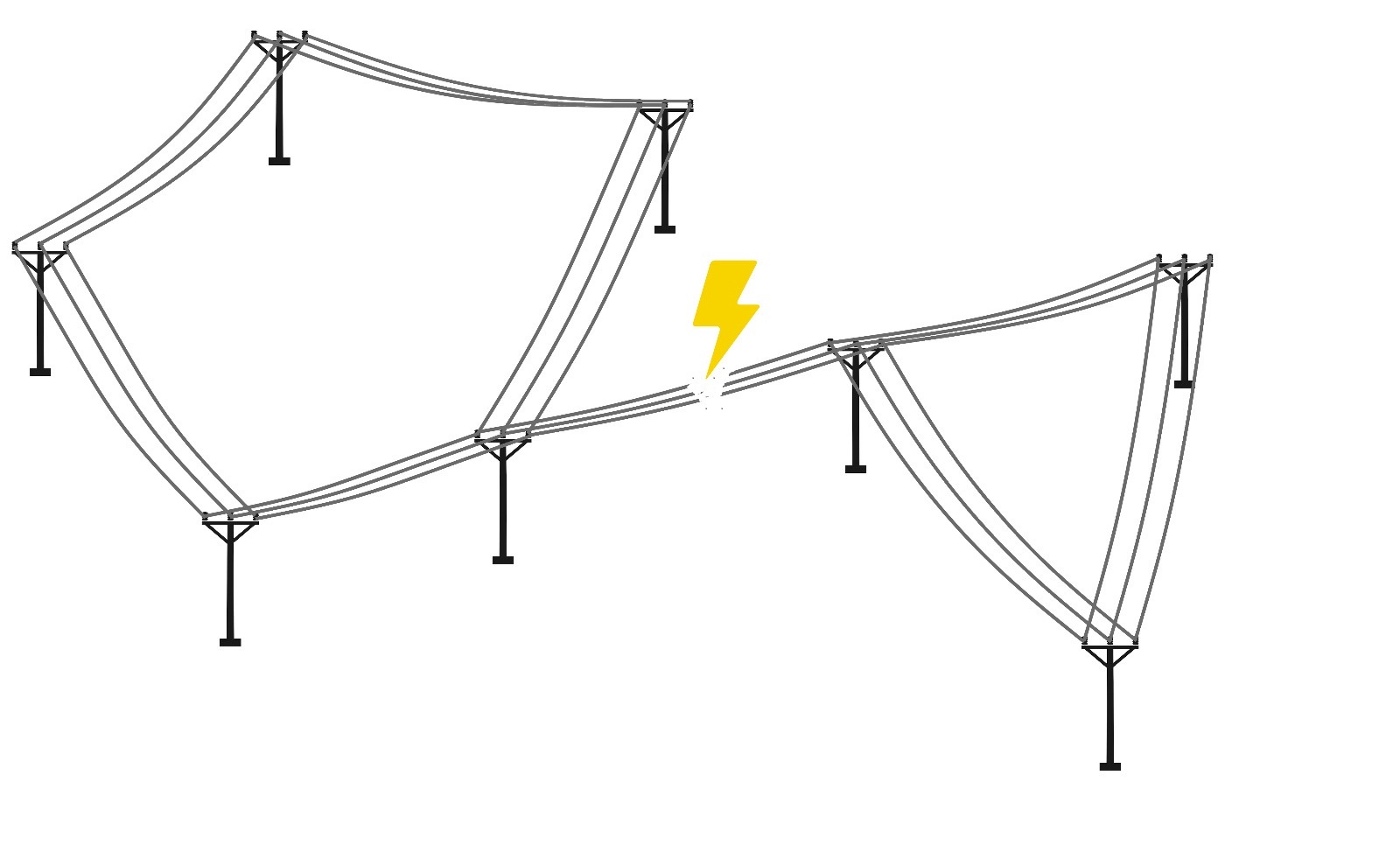}
\caption{An illustration of network infrastructure where resilience to single-link failures is an operational requirement.}
\label{fig:network_resilience}
\end{figure}

Beyond its theoretical significance, the 2-Edge-Con\-nec\-tiv\-i\-ty Augmentation problem naturally models the design and upgrade of resilient infrastructure networks \cite{kerivin2005design}.
A prominent example arises in telecommunication networks, where operators expand existing
topologies with redundant connections to guarantee survivability.
In such settings, a severed cable should not interrupt service; the goal is therefore to choose a
minimum-cost set of additional links that ensures an alternative route remains available between
the affected parts of the network.
Closely related requirements also appear in power transmission planning, where the network must
tolerate single-line outages without causing wider service disruption.
Fig.~\ref{fig:network_resilience} illustrates a conceptual network setting in which this type
of resilience is required.

Furthermore, from a network capacity
perspective, this problem is equivalent to increasing the maximum
flow between any pair of nodes from one to two, assuming uniform capacities on all edges.
Another application is in half-duplex communication networks, where 2-edge-connectivity enables bidirectional communication between node pairs by using two edge-disjoint paths for opposite directions.

As detailed in Section~\ref{sec:preliminaries}, this problem fundamentally reduces to an equivalent problem on a tree. 
From that perspective, 
the objective can be viewed as building or enabling a desired tree topology by 
combining candidate tree-path segments at minimum cost.

Due to the NP-hardness of 2-Edge-Connectivity Augmentation, finding exact optimal solutions quickly becomes intractable as graph size grows, making fast heuristics essential in practical settings.
We first focus on improving the leading greedy heuristic for this problem.
Prior work on this heuristic introduced sensible structural reductions, but applied them only once before greedy selection began.
In this work, we interleave these reductions throughout the entire greedy selection process while also lowering the overall time complexity of the algorithm.

Building upon this improved algorithmic foundation, we turn to machine learning to further enhance solution quality.
Motivated by the recent success of learning-based approaches in combinatorial optimization, we develop, to the best of our
knowledge, the first learning-based method for the 2-Edge-Connectivity Augmentation problem. 
We combine a graph neural network (GNN) \cite{velivckovic2023everything} with greedy heuristics for this problem.
Following a standard paradigm in neural combinatorial optimization, the model learns structural patterns from small problem instances and is then deployed to guide heuristics on much larger graphs.
The GNN runs once before the heuristic process to score every candidate augmenting edge, and those scores remain fixed while the heuristic uses them at each greedy decision step.

Although the framework we present is applicable to both weighted and unweighted variants, and is shown to be effective on both, we primarily focus our experiments on the unweighted case.
This choice is supported by the prior computational study \cite{2-edge-aug}, which reports that unweighted instances are considerably more challenging:
their iterative Lagrangian-based heuristic quickly solved the weighted variant to optimality in nearly all cases, and integer linear programming also converged substantially faster on weighted instances.

Throughout the paper, solution quality is primarily measured by the \textit{optimality gap}.
For a solution represented by a set of selected augmenting edges $S$, we define it as
\[
\frac{(\mathrm{cost}(S) - \mathrm{OPT})}{\mathrm{OPT}} \times 100\%,
\]
where $\mathrm{cost}(S)$ is the total cost of the selected augmenting edges and $\mathrm{OPT}$ is the cost of an optimal solution.
The \textit{approximation ratio} of an algorithm is the worst-case value of $\mathrm{cost}(S)/\mathrm{OPT} = 1 + \text{gap}/100$ over all problem instances.
In the unweighted case considered in our experiments, $\mathrm{cost}(S)$ reduces to the number of selected edges $|S|$.
Thus, an optimal solution has gap $0\%$, while smaller positive values indicate better heuristic performance.

The main contributions of this work for the 2-Edge-Connectivity Augmentation problem are as follows:
\begin{itemize}
    \item \textbf{Improved heuristic with stronger complexity guarantees:} We efficiently integrate
    structural problem reductions continuously with greedy selection throughout the solving
    process. While prior work required $O(N^2 \cdot E)$ time and up to $O(N \cdot E)$ memory
    for greedy selection preceded by only initial reduction preprocessing (where $N$ is the number of nodes and $E$ is the number of augmenting edges),
    our implemented GC-R interleaves reductions dynamically within greedy selection in $O(N \cdot E)$ time and $O(R)$ memory, where $R$ is the size of the set cover formulation.
    Crucially, to overcome the rigidity of the $O(N \cdot E)$ runtime, we theoretically design algorithms that lower the time complexities to $O(R + \min(N^2, R \log N))$ in the unweighted case and $O(N^2 + R \log N)$ in the weighted case.
    \item \textbf{GNN-guided heuristic:} We introduce the
    first ML approach to 2-Edge-Connectivity Augmentation, where a lightweight GNN
    trained on 30-node graphs guides the heuristic. Evaluated on the unweighted variant,
    the GNN-guided heuristic reduces the average optimality gap by 68--100\% on
    out-of-distribution instances of varying sizes for which optima are known, and
    shows similarly strong empirical improvements over greedy baselines on graphs
    with millions of nodes, without introducing any asymptotic overhead and remaining practical.
    \item \textbf{Unsupervised loss and per-instance optimization:}
    We derive a differentiable upper bound on expected solution cost
    that serves both as a training objective and as a test-time
    per-instance gradient optimization target, further improving performance.
\end{itemize}

The remainder of this paper is organized as follows.
Section~\ref{sec:preliminaries} formalizes the problem and describes the baseline heuristic.
Section~\ref{related_work} surveys related work on approximation algorithms and neural combinatorial optimization.
Section~\ref{sec:gcr-heuristic} introduces the GC-R heuristic and presents an efficient algorithm for its implementation with complexity analysis.
Section~\ref{sec:ml} introduces the ML-guided framework, training objectives, per-instance optimization, and analyzes its runtime complexity.
Section~\ref{sec:experiments} describes the training setup and evaluates solution quality and runtime across diverse graph distributions and sizes.
Section~\ref{sec:conclusions} draws conclusions and discusses avenues for future work.

\section{Preliminaries}
\label{sec:preliminaries}
\subsection{Problem Formulation}
Given an undirected connected graph $G = (V_G, E_G)$ and a set of candidate augmenting edges $E_A$, each with cost $w_e > 0$,
the \textit{2-Edge-Connectivity Augmentation} problem is to find a minimum-cost subset $S \subseteq E_A$ such that the augmented graph becomes 2-edge-connected:
\[
\min_{S \subseteq E_A} \sum_{e \in S} w_e
\quad \text{s.t.} \quad
(V_G,\, E_G \cup S) \text{ is 2-edge-connected.}
\]

This problem on general graphs can be reduced to an equivalent problem on a tree,
with the 2-edge-connected components of the original graph being nodes and the bridges (edges whose removal disconnects the graph) being the edges of such a tree.
Conversion to a tree is done by finding the bridges in $O(|V_G|+|E_G|)$ \cite{tarjan1974note} and contracting the 2-edge-connected components between them into single nodes.
Each augmenting edge maps to a link between the two tree nodes that are the images of its original endpoints.
Augmenting edges with both endpoints in the same 2-edge-connected component map to self-loops and provide no coverage; 
we discard such edges and let $E \subseteq E_A$ denote the remaining valid candidate edges.
We denote the residual tree by $T = (V, E_T)$. The problem is then:
\[
\min_{S \subseteq E} \sum_{e \in S} w_e
\quad \text{s.t.} \quad
(V,\, E_T \cup S) \text{ is 2-edge-connected.}
\]
In the unweighted variant ($w_e = 1$ for all $e$), the objective reduces to minimizing $|S|$.

Because of this equivalence, the unweighted variant is known in the theoretical literature as the Tree Augmentation Problem (TAP) \cite{nutov2021tree}, 
and its weighted counterpart as the Weighted Tree Augmentation Problem (WTAP) \cite{iglesias2017coloring}.
Throughout this paper, we work with this equivalent tree formulation, 
where $T$ has $N$ nodes and $E$ denotes the set of candidate augmenting edges.

\subsection{The Greedy Cover Heuristic}
Our work builds upon the computational study by Bang-Jensen et~al.~\cite{2-edge-aug} which conducted a rigorous evaluation of various construction heuristics and concluded that Greedy Cover (GC) is the strongest heuristic among those tested.
In GC, the problem is defined as a set covering problem where the tree edges (bridges) act as the elements to be covered, and each available augmenting edge represents a set comprising all bridges along the unique tree path between its endpoints.
Activating an augmenting edge covers its corresponding set, securing those bridges against single-link failures.

We denote by $P(e)$ the set of bridges on the unique tree path of an augmenting edge $e$, and define the \textit{coverage} metric as
\[
\mathrm{coverage}(e) = \frac{|P(e)|}{w_e},
\]
measuring the number of bridges secured per unit cost.
In the unweighted variant ($w_e = 1$), coverage reduces to $|P(e)|$.
We use $R = \sum_{e \in E} |P(e)|$ to denote the total number of bridge--augmenting-edge incidences in the set cover formulation, equivalently the sum of all candidate tree-path lengths.
Since each tree path has length at most $N-1$, $R$ is bounded by $O(N \cdot E)$.

At each iteration, GC selects a candidate augmenting edge with maximum coverage over the yet-uncovered bridges.
Since each selection secures at least one previously uncovered bridge, there are at most $N-1$ iterations.
Throughout this paper, GC refers strictly to this standalone heuristic without any reductions described in the rest of the paper.

While prior work~\cite{2-edge-aug} modeled the problem via an explicit $(N-1) \times E$ binary cover matrix taking $O(N \cdot E)$ memory and recomputed coverages from scratch in $O(N^2 \cdot E)$ time, we provide a more efficient, sparse implementation of GC that runs in $O(N \cdot E)$ time and $O(R)$ memory.
For each augmenting edge, we store its covered bridges, and for each bridge, we store the augmenting edges that cover it; these two sparse incidence lists together require only $O(R)$ memory.
An array of residual coverages allows the best augmenting edge to be found by scanning all $E$ candidates in $O(E)$ time per iteration, for $O(N \cdot E)$ time overall.
After selecting an augmenting edge, we scan its bridge list and, for each previously uncovered bridge, traverse its incidence list to identify exactly the augmenting edges whose residual coverages must be updated.
Each incidence causes at most one coverage update; therefore all such updates take $O(R)$ time in total.

Although conceptually straightforward, we consider this efficient implementation an essential preliminary contribution: establishing a baseline that is not needlessly slow is necessary for honest evaluation, 
since an inflated baseline would make any proposed improvement look better than it is. 
This implementation was not separately benchmarked, as the runtime experiments instead used faster GC variants described later.

\subsection{Reductions in Prior Work}
\label{sec:reductions}
Central to the reduction procedure is the notion of one augmenting edge being a subset of another.
We say that an augmenting edge $e'$ is a \textit{subset} of another augmenting edge $e$ if the tree path of $e'$ is contained in the tree path of $e$ and $w_{e'} \ge w_e$. 
In the unweighted variant, this cost constraint is trivially met.

In \cite{2-edge-aug}, the initial tree is simplified during a preprocessing phase via a procedure referred to as \textit{reductions}, which repeats the following three operations until none produces any change:
\begin{enumerate}
    \item \textbf{Reducing the graph to a tree:} Contract 2-edge-connected components to form a residual tree, as detailed in Section~\ref{sec:preliminaries}.
    \item \textbf{Subset removal:} Remove augmenting edges that are subsets of other augmenting edges.
    \item \textbf{Forced selection:} Add to the solution every augmenting edge that is the only one covering some bridge.
\end{enumerate}
After these initial reductions, GC is applied until all bridges are covered.
At the end of this procedure, solution edges are traversed in descending order of cost, 
and an edge is removed if all of the bridges it covers are covered by a combination of other edges in the solution.
We call this post-processing step \textit{redundancy elimination}; it is called \textit{trimming} in \cite{2-edge-aug}.
Hence, the final solution is obtained.

Subset removal uses a dynamic programming scheme similar to the distance-propagation technique of Frederickson and Ja'Ja'~\cite{frederickson1981approximation}.
First, the tree-path length of every augmenting edge is computed.
A table $DP[N][N]$ is then maintained over all pairs of tree nodes:
augmenting edges are processed in decreasing order of path length, and each edge propagates its coverage to all sub-paths of its tree path, 
so that $DP[a][b]$ records the minimum cost of an augmenting edge whose path contains the path from $a$ to $b$.
Any augmenting edge whose path is thus contained in another augmenting edge of no greater cost is identified as a subset and removed.
The complexity of this procedure in both time and memory is $O(N^2)$, resulting in an overall time complexity of $O(N^3)$ for potential $O(N)$ iterations.

Forced selection identifies forced edges by recomputing, on the current residual tree, how many augmenting edges cover each bridge.
A single pass of this computation takes $O(N \cdot E)$ time, and since there can be $O(N)$ iterations, the overall complexity is $O(N^2 \cdot E)$.

We do not include prior work's GC with static preprocessing reductions as a separate baseline: in our initial testing (omitted for brevity), it improved only slightly over plain GC while incurring an expensive $O(N^2 \cdot E)$ overhead. 
This is precisely what originally motivated us to interleave reductions throughout greedy selection.

\section{Related Work}
\label{related_work}

\subsection{Algorithms for 2-Edge-Connectivity Augmentation}
Significant theoretical attention has been directed toward improving the approximation ratio for 2-Edge-Connectivity Augmentation.
Over a long line of work, the approximation ratio for unweighted TAP has been gradually improved from the initial factor 2~\cite{frederickson1981approximation} through a sequence of refinements~\cite{nagamochi2003tap, even2009tap, adjiashvili2018beating, grandoni2018improved}, very recently reaching $4/3$ by Kortsarz~\cite{kortsarz43}.
The Weighted Tree Augmentation Problem (WTAP) had a long-standing 2-approximation barrier~\cite{frederickson1981approximation}, which remained the best known guarantee for several decades.
The first improvement to below 2 in the general setting was achieved by Traub and Zenklusen~\cite{traub2022better}, obtaining a $(1 + \ln 2 + \varepsilon) < 1.694$ approximation.
Very recent work~\cite{cohenaddad2026strong} has further improved the ratio to $1.49$ using strengthened LP relaxations and rounding techniques.

However, a persistent theme in this line of work is the gap between worst-case theoretical guarantees and average-case empirical performance.
The computational study \cite{2-edge-aug} reports that the simple Greedy Cover heuristic achieves an overall average optimality gap below $10\%$ across both weighted and unweighted instances---far better than the worst-case ratio of any known approximation algorithm would suggest.
Restanio~\cite{restanio2023empirical} profiled five approximation algorithms for unweighted TAP---Frederickson~\cite{frederickson1981approximation}, Nagamochi~\cite{nagamochi2003tap}, Even~\cite{even2009tap}, Adjiashvili~\cite{adjiashvili2018beating},
and Grandoni~\cite{grandoni2018improved}---on instances with up to 1000 nodes and found that a simple randomized algorithm (run 100 times, best taken) is competitive with all of them while being faster, simpler to implement, and using less memory.
Notably, the underlying heuristic in each of those runs adds random edges without checking whether they cover any uncovered bridge, making it arguably weaker per run than even Uniform Useful Selection (Section~\ref{useful_selection_experiments}), which itself is significantly outperformed by Greedy Cover---indicating that these approximation algorithms offer little practical benefit over simpler approaches.
Fonseca Faraj et~al.~\cite{fonsecafaraj2024engineering} provided the first implementation and experimental evaluation of the Traub--Zenklusen sub-2 approximation algorithms~\cite{traub2022better, traub2022local} for the closely related Weighted Connectivity Augmentation Problem, which generalizes 2-Edge-Connectivity Augmentation to increasing edge-connectivity from $k$ to $k{+}1$.
Both approximations were found to be orders of magnitude slower than an integer linear programming solver even on tiny instances.

The $4/3$ TAP algorithm of Kortsarz~\cite{kortsarz43} has stated running time $O(m\sqrt{n})$, which is asymptotically faster than the preceding best-ratio TAP approximation algorithms.
However, the algorithm relies on a ``shadow completion'' preprocessing step that, for every augmenting edge, 
materializes all augmenting edges whose tree path is a strict subpath of it---even if they were absent from the original instance. 
This can inflate the working set of edges to $O(n^2)$, and thus the memory footprint, regardless of how sparse the original instance is.
Furthermore, the complex structural invariants the algorithm must maintain make its actual implementation highly non-trivial.
The paper itself notes that whenever hidden time constants are large, a simpler algorithm should be used in practice.
No implementation or experimental evaluation has been reported to date, so its practical runtime behavior and average-case solution quality remain unknown.

These findings collectively suggest that improving average-case solution quality through lightweight, practically efficient methods---the focus of the present work---is a complementary and largely orthogonal goal to advancing worst-case approximation ratios.

\subsection{Neural Combinatorial Optimization}
Combinatorial optimization is usually approached with exact algorithms, approximation algorithms, and heuristics. Machine learning widens this picture by learning heuristics and decision rules from data instead of specifying them entirely by hand.
Neural combinatorial optimization is the study of such learning-based methods for combinatorial problems \cite{BENGIO2021405,cappart2023combinatorial}.
Discrete optimization was already studied in the 1980s by utilizing Hopfield networks \cite{Hopfield_network}.
Modern deep learning is used both as standalone heuristics and as components that support classical solvers. This flexibility helps when domain expertise is limited or when one architecture is reused across related tasks.

Real-world instances often come from specific data distributions, unlike the broad worst-case scenarios classical methods typically address. Learning-based models can exploit these regularities to achieve better practical performance.
For tasks requiring optimality proofs, integer programming solvers like SCIP \cite{achterberg2009scip} remain essential. Here, efficient learned heuristics can still provide strong feasible solutions for warm starts, which help prune the search tree and speed up computation.

Within neural combinatorial optimization, routing and the traveling salesman problem remain the main benchmarks \cite{Vinyals2015PointerN,bello2016neural,Kool2018AttentionLT,joshi2019efficient,learning_tsp_requires}.
Related work covers satisfiability \cite{selsam2018learning}, maximum independent set \cite{li2018combinatorial}, vertex cover \cite{ahn2020learning}, graph coloring \cite{zhou2016reinforcement}, maximum clique \cite{gu2021pointer}, and other graph problems \cite{erdos,dai2017learning}.
Most of these settings use a graph as input, so graph neural networks \cite{velivckovic2023everything} and message-passing layers are the default encoders \cite{gilmer2017neural,kipf2016semi,velivckovic2017graph,bronstein2021geometric}.
Training may use labels from exact or heuristic solvers, reinforcement-style sequential objectives, or differentiable relaxations of the cost \cite{Vinyals2015PointerN,bello2016neural,erdos}.
The machine learning model may serve purely as a solution predictor or may be composed with a classical solver in several different ways \cite{Pozgaj2024}.
There has also been growing interest in approaches that embed classical algorithmic structure into the neural architecture itself when tackling combinatorial optimization problems \cite{Georgiev2023NeuralAR, povzgaj2025knarsack, he2025primal}.

To the best of our knowledge, machine learning has not yet been applied to 2-Edge-Connectivity Augmentation.
Covering tree bridges with augmenting edges admits a standard set cover formulation.
Neural techniques have been explored for set cover in only a small number of prior studies.
Boltzmann-machine \cite{ackley1985learning} formulations for approximate weighted set cover predate the recent wave of deep graph models \cite{hifi2000neural}.
More recent methods use GNN scores before exact optimization: for problems with implicitly defined candidate sets, one approach prunes the state space to accelerate column generation \cite{yuan2022neural}, whereas for explicit candidates, another discards low-scoring sets before solving an integer program \cite{shafi2023graph}.
In this paper, by contrast, GNN scores are not used to prune candidates but to directly guide greedy selection during solution construction.

\section{Greedy Cover with Reductions (GC-R)}
\label{sec:gcr-heuristic}

While prior work~\cite{2-edge-aug} sets the groundwork for very sensible reductions, it neither fully exploits them nor provides fast algorithms for them.
Namely, prior work applies reductions only at the beginning, 
instead of reapplying them after each edge selection made by the GC heuristic.
A strong motivation for interleaving reductions with greedy selection is the fact that every forced edge selected during the reduction process belongs to an optimal solution of the residual problem.
Furthermore, the overall $O(N^2 \cdot E)$ time complexity and the subset removal's potentially dominating $O(N^2)$ memory complexity leave room for algorithmic improvement.
We propose an improved heuristic, Greedy Cover with Reductions (GC-R),
which interleaves reductions with greedy selection while matching the overall time 
and memory complexity of the baseline GC heuristic.

\subsection{Reduction Subroutines}

We design two subroutines used for reductions within GC-R.

\begin{figure}[htbp]
\centering
\includegraphics[width=0.8\columnwidth]{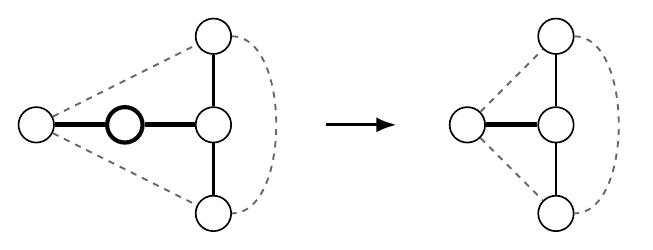}
\caption{An example of chain contraction. The chain is contracted into a single tree edge. Solid edges are tree edges, and dashed edges are augmenting edges.}
\label{fig:chain_contraction}
\end{figure}

\textbf{Chain contraction.} 
To simplify the problem structure without losing information, we identify and contract \textit{chains}. 
A chain is a path in the tree where every internal node has a degree of exactly 2, and no augmenting edge is incident to any of these nodes. 
Any augmenting edge that covers a portion of a chain necessarily covers it entirely, making the chain structurally equivalent to a single tree edge. 
We contract all chains into single edges so they do not mislead the heuristic into structurally weaker decisions by inflating the number of bridges covered by certain augmenting edges.
Chains are identified in $O(N)$ time by traversing degree-2 nodes; updating the coverage of augmenting edges after each contraction takes $O(E)$ time.
An example of chain contraction is illustrated in Fig.~\ref{fig:chain_contraction}.

\textbf{Node-incident subset removal.} 
This subroutine removes augmenting edges with an endpoint at some target node of the tree that are subsets of other augmenting edges.
Supersets of such edges either also have an endpoint at the same node or have a path that passes through that node.
We first assign distinct identifiers to each subtree incident to the target node, 
allowing us to quickly filter which augmenting edges pass through it by checking if their endpoint identifiers differ.
Such traversing paths are then split at the target node into two sub-paths and treated as separate potential supersets.
Then, we run a depth-first search from the target node and propagate information about potential superset costs upstream.
Paths that are found to be subsets of cheaper or equally costly downstream paths are removed.
A single invocation on a given target node runs in $O(N+E)$ time, as scanning all augmenting edges takes $O(E)$ time and the subsequent tree traversal takes $O(N)$ time once the paths incident to or passing through the target node are identified.

\subsection{The GC-R Algorithm}
\label{the_GCR_algorithm}
We describe the overall algorithmic scheme in Algorithm~\ref{alg:gcr}.

\begin{algorithm}[!htbp]
\caption{Greedy Cover with Reductions (GC-R)}
\label{alg:gcr}
\begin{algorithmic}
\STATE \textbf{Input:} Tree $T = (V, E_T)$, augmenting edges $E$ with associated costs $w_e$
\STATE \textbf{Conversion to set cover}
\STATE \textbf{Preliminary subset removal}
\STATE \textbf{Cover-tracking initialization}
\WHILE{uncovered bridges remain}
    \WHILE{there are forced edges}
        \STATE \textbf{Forced-edge contraction:} Add a forced edge to the solution; contract nodes along its path into a single node
        \STATE \textbf{Contracted node-incident subset removal}
    \ENDWHILE
    \STATE \textbf{Chain contraction}
    \STATE \textbf{Greedy selection:} Flag an edge maximizing coverage score as forced
\ENDWHILE
\STATE \textbf{Redundancy elimination:} In ascending order of coverage score, remove redundant solution edges
\end{algorithmic}
\end{algorithm}

\textbf{Conversion to set cover} translates the problem into a set cover formulation. To achieve this, we perform a depth-first search from an arbitrary node 
and record the tree depth and parent of each node. 
We then identify the tree path for each augmenting edge by traversing upstream to the lowest common ancestor of its endpoints.
The total number of operations corresponds to the sum of the tree-path lengths across all augmenting edges, which is $O(N \cdot E)$ in the worst case.

\textbf{Preliminary subset removal} removes all subset edges from the initial tree before the main loop begins.
This is achieved by sequentially applying the node-incident subset removal subroutine to every node, taking $O(N \cdot E)$ time in total.

\textbf{Cover-tracking initialization} initializes the cover-tracking data structure in $O(N \cdot E)$ time by computing, for each tree edge, how many augmenting edges cover it and which ones they are.
During the main loop, each step incrementally updates these cover-tracking counts and active-edge sets as edges are contracted or removed; we omit the full implementation details for brevity.

\begin{figure}[htbp]
\centering
\includegraphics[width=0.8\columnwidth]{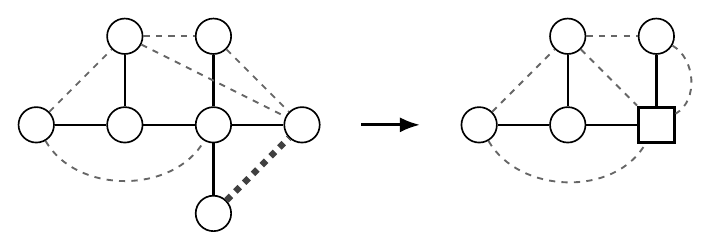}
\caption{Forced-edge contraction: the path of the forced edge (bold) is contracted into a single node (square).}
\label{fig:forced_contraction}
\end{figure}

\textbf{Forced-edge contraction} adds a forced edge to the solution and contracts the nodes along its path into a single node while updating the tree structure.
Because all subset edges have been removed prior to this step, any remaining augmenting edge with both endpoints on the contracted path must be strictly cheaper than the forced edge; 
in the unweighted variant, no such edge exists.
Any augmenting edge with both endpoints on the contracted path is discarded, as it provides no further coverage.
We define \textit{trimmed paths} as those augmenting edges that share at least one tree edge with the contracted path but are not entirely contained within it.
We distinguish two types of trimmed paths: \textit{pass-through} trimmed paths, which traverse the contracted path entirely, and \textit{incident} trimmed paths, which have exactly one endpoint terminating on the contracted path.
For any incident trimmed path, its endpoint on the contracted path is moved to the new contracted node.
A single invocation of this step therefore runs in $O(N + E)$ time.
Across the entire algorithm, each contraction reduces the number of tree nodes, so forced-edge contraction contributes $O(N \cdot E)$ in total.
After this step, some edges might become subsets and are therefore removed in the subsequent step.
This contraction operation is visualized in Fig.~\ref{fig:forced_contraction}.

\begin{figure}[htbp]
\centering
\includegraphics[width=0.8\columnwidth]{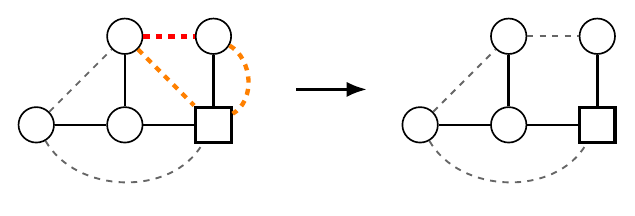}
\caption{Node-incident subset removal applied at the contracted node (square). 
The two orange augmenting edges are subsets of the red augmenting edge, and are consequently removed.}
\label{fig:node_incident_subset}
\end{figure}

\textbf{Contracted node-incident subset removal} applies the node-incident subset removal subroutine to the contracted node, removing edges that became subsets as a result of the forced-edge contraction.
Only augmenting edges with one endpoint at the contracted node can become subsets;
their potential supersets are other such edges or edges whose path passes through the contracted node.
Removing these edges may expose additional forced edges in the following iteration.
The complexity of this step across the entire algorithm is also $O(N \cdot E)$,
as it can be run at most $O(N)$ times following the addition of forced edges.
Fig.~\ref{fig:node_incident_subset} shows this subset removal applied at the contracted node from Fig.~\ref{fig:forced_contraction}.

\textbf{Chain contraction} contracts every chain into a single tree edge, utilizing the chain contraction subroutine defined previously.
Across the entire algorithm, this step contributes $O(N \cdot E)$ time in total.

\textbf{Greedy selection} selects the augmenting edge with maximum coverage and flags it as forced, triggering the reduction loop in the next iteration.
This is the standard GC selection step and runs in $O(E)$ time using the maintained cover-tracking data structure.

\textbf{Redundancy elimination} performs a post-processing pass over the solution edges, removing any that are made unnecessary by the others.
We maintain, for each bridge, a count of how many solution edges cover it.
Solution edges are sorted by coverage score and traversed in ascending order; an edge is removed if every bridge it covers has a count greater than one, 
after which the counts of its bridges are decremented.
Sorting the at most $N-1$ solution edges takes $O(N \log N)$ time and bridge coverage operations take $O(R)$ time in total, giving $O(R + N \log N)$ time, which is practically bounded by $O(R)$.

Combining the steps above, the iterative reduction process in GC-R runs in total $O(N \cdot E)$ time.
This matches the asymptotic complexity of GC itself while allowing reductions to be interleaved throughout the greedy construction. 
By contrast, reapplying the preprocessing reductions from Section~\ref{sec:reductions} after each greedy choice would retain $O(N^3)$ time for subset removal and $O(N^2 \cdot E)$ time for forced-edge identification. 
Thus, GC-R performs reductions more thoroughly at no additional asymptotic cost compared to the greedy baseline.

GC-R inherits $O(R)$ memory footprint from GC and adds no overhead, since its reductions operate on the same cover-tracking data structure.
By contrast, the subset removal procedure in prior work allocates a dense $DP[N][N]$ table on top of this, requiring $O(N^2)$ additional memory regardless of the instance structure.
On sparse graphs where $E = O(N)$ and augmenting-edge paths are short, $R$ can be significantly smaller than $N^2$; the prior work's $O(N^2)$ table therefore dominates and may exceed the memory that GC itself needs.
GC-R avoids this overhead entirely.

\subsection{Observed Worst-Case Behavior}

\begin{figure}[!htbp]
\centering
\includegraphics[width=\columnwidth]{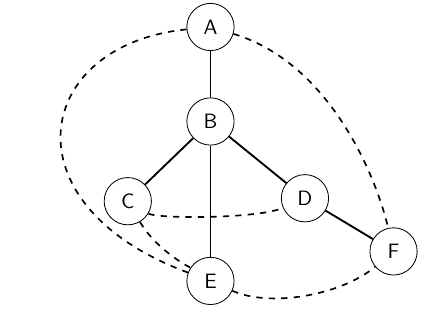}
\caption{Example of a small graph where GC-R could yield an optimality gap of $50\%$.
Both (A, F) and (E, F) cover 3 bridges, so GC-R might first select (E, F) instead of the optimal (A, F).
After node contraction and subset removal, only 3 nodes and 2 augmenting edges remain---say (A, E) and (C, E)---both of which must be chosen.
The resulting solution has size 3 with no redundant edge, whereas the optimal solution has size 2.}
\label{fig:gcr_50_gap}
\end{figure}

We give no formal guarantee of solution quality of GC-R for the unweighted augmentation that we focus on.
However, we report that the worst optimality gap observed during our experiments was $50\%$, though it is quite possible that the worst-case approximation ratio of the algorithm exceeds this value.
This worst case occurred on small graphs where each deviation from the optimal solution has a large impact on the optimality gap. On larger instances, the worst optimality gap found was much lower.
Fig.~\ref{fig:gcr_50_gap} shows an example of a small graph where GC-R has an optimality gap of $50\%$.
It could be used as a primitive to construct arbitrarily large graphs with the same optimality gap,
by replicating the structure around node B.

\subsection{Implementation and Faster Algorithms for GC and GC-R}
\label{sec:faster-algorithmic-complexity}

Our GC-R based experiments rely on the $O(N \cdot E)$ implementation from Section~\ref{the_GCR_algorithm}. 
Although this implementation handles most cases well, it eventually encounters computational bottlenecks on very large-scale instances with millions of nodes and edges (see Section~\ref{sec:runtime-evaluation}). 
This suggested that the $O(N \cdot E)$ algorithm is overly rigid 
compared to the actual size of the underlying set cover problem, denoted by $R$.
Since $R = \sum_e |P(e)|$, it effectively represents $E$ times the average tree-path length. 
Because these tree paths consist of at most $N-1$ edges, it structurally guarantees that $R \leq N \cdot E$.

Building on this insight, we derived faster algorithms for GC and GC-R whose time bounds scale closer to $R$. 
For readability, the full algorithmic details are deferred to \hyperref[app:faster-algorithmic-complexity]{the Appendix}; here we summarize only the resulting bounds.
Unweighted GC can be implemented in $O(R)$ time, weighted GC in $O(R \log N)$ time, unweighted GC-R in $O(R + \min(N^2, R \log N))$ time, and weighted GC-R in $O(N^2 + R \log N)$ time.
All of these variants retain the same $O(R)$ memory footprint.
These bounds show that the aforementioned bottlenecks can be overcome asymptotically, 
with no apparent large hidden constants.

All experiments involving plain GC and its ML-guidance variant were run using the $O(R \log N)$ weighted GC implementation, 
as the ML-guidance assigns real-valued edge scores and therefore requires the weighted variant.
This faster implementation was essential for achieving rapid runtimes on our largest instances while preserving strong solution quality.
We also implemented the $O(R)$ unweighted GC variant, but did not benchmark it separately. 
Although the analogous faster GC-R variants were not implemented or experimentally evaluated in this paper, 
the observed speed of the $O(R \log N)$ GC implementation suggests that they could plausibly attain comparable runtimes while retaining the solution-quality benefits of the reductions.

\section{2-Edge-Connectivity Augmentation and Machine Learning}
\label{sec:ml}
We train a neural network to assign an inclusion probability to each candidate augmenting edge for the 2-Edge-Connectivity Augmentation problem.
These probabilities are then incorporated into the construction heuristics.
The training algorithm itself remains fixed, independent of the chosen construction heuristic.

\subsection{Model}
\label{Model}

Our architecture pairs a Graph Neural Network (GNN) encoder with a Multi-Layer Perceptron (MLP) link predictor.
The GNN runs on the \emph{original instance graph}---the same graph the heuristic sees, with \emph{both} edge kinds present: tree edges and candidate augmenting edges.
The encoder outputs node embeddings; the link predictor turns the pair of embeddings at each augmenting edge into an inclusion probability.

\textbf{Input features.}
Each node $v$ carries a 2-dimensional vector: its degree $\deg(v)$ and the average degree of its neighbors $\frac{1}{\deg(v)}\sum_{u \in \mathcal{N}(v)} \deg(u)$.
These features are cheap, permutation-invariant, and summarize local structure relevant to bridge coverage.
Each undirected edge $(u,v)$ is labeled by a binary \emph{type}: tree edge or candidate augmenting edge.
During message passing, that label selects a learned embedding $\mathbf{e}_{uv} \in \mathbb{R}^H$ (one vector per type), which is concatenated with the neighboring node representation, so neighbors are distinguished by whether an incident link is part of the current tree or a possible augmentation.
Augmenting edges are encoded only by their type; a natural extension for the weighted case would be to include the normalized augmenting-edge cost as an additional parameter during message passing.

\textbf{GNN encoder.}
We implement the encoder as a 3-layer edge-aware GraphSAGE network \cite{sage}.
\begin{align}
\mathbf{m}_v^{(\ell)} &= \text{MEAN}_{u \in \mathcal{N}(v)} \, \text{MLP}_{\text{msg}}^{(\ell)}\!\big[\mathbf{h}_u^{(\ell-1)} \,\|\, \mathbf{e}_{uv}\big], \\
\mathbf{h}_v^{(\ell)} &= \text{ReLU}\!\Big(\text{BN}\!\big(\text{MLP}_{\text{upd}}^{(\ell)}\!\big[\mathbf{h}_v^{(\ell-1)} \,\|\, \mathbf{m}_v^{(\ell)}\big]\big)\Big).
\end{align}
We stack $L=3$ such layers. The two node scalar features are first linearly mapped to $\mathbb{R}^H$ to obtain $\mathbf{h}_v^{(0)}$.
Both $\text{MLP}_{\text{msg}}^{(\ell)}$ and $\text{MLP}_{\text{upd}}^{(\ell)}$ are two-layer MLPs with hidden dimension $H$ and internal ReLU activations, mapping $2H \to H \to H$.
The message outputs are mean-pooled into $\mathbf{m}_v^{(\ell)}$, and $\text{MLP}_{\text{upd}}^{(\ell)}$ fuses $\mathbf{h}_v^{(\ell-1)}$ with $\mathbf{m}_v^{(\ell)}$, followed by batch normalization and ReLU; $\|$ denotes concatenation.

\textbf{Link predictor.}
Given the final node embeddings $\mathbf{h}_u$ and $\mathbf{h}_v$ for an augmenting edge $(u,v)$, we form a $4H$-dimensional feature vector $[\mathbf{h}_u \,\|\, \mathbf{h}_v \,\|\, \mathbf{h}_u \odot \mathbf{h}_v \,\|\, |\mathbf{h}_u - \mathbf{h}_v|]$
where $\odot$ denotes element-wise multiplication.
This vector is passed through a 3-layer MLP ($4H \to H \to H/2 \to 1$) with ReLU activations and batch normalization in the hidden layers, followed by a sigmoid output that yields the predicted probability $p_{uv} \in [0,1]$.

\textbf{Model size.}
The hidden dimension is set to $H = 64$, resulting in a model with approximately 103K trainable parameters.
This compact size is a deliberate design choice: the model is intended to provide lightweight guidance to the algorithmic heuristic rather than to solve the problem end-to-end, and a small model generalizes better to out-of-distribution instances.

\textbf{Architecture selection.}
We experimented with alternative GNN architectures including edge-aware variants of GCN \cite{kipf2016semi}, GIN \cite{gin}, and GAT \cite{velivckovic2017graph}, but none matched the performance of the edge-aware GraphSAGE model, likely because its neighborhood aggregation preserves a clearer distinction between a node's own representation and information propagated through different edge types. MLP-based models operating only on handcrafted edge features also underperformed, indicating that relational message passing is important.

\subsection{Model Training}
\subsubsection{Supervised Learning}
\label{chap:Supervised learning}
In the supervised setting, each training example consists of a problem instance, with its corresponding optimal solution serving as the label. Optimal solutions are obtained via the integer linear programming solver SCIP \cite{achterberg2009scip}. We train the model to predict labels of augmenting edges. Edges in the solution are labeled with 1 and those not in the solution are labeled with 0. The loss function used is binary cross-entropy.
When an instance admits multiple optimal solutions, one is selected arbitrarily for labeling.

\subsubsection{Unsupervised Learning}
\label{chap:Unsupervised learning}

Unsupervised learning avoids the need for labeled optimal problem solutions, which can be computationally expensive to obtain on larger graphs.
Karalias and Loukas~\cite{erdos} propose an unsupervised learning framework for combinatorial optimization on graphs, inspired by Erd\H{o}s' probabilistic method.
A neural network outputs, for each binary decision variable, an inclusion probability, defining a product of independent Bernoulli distributions over candidate solutions.
Applying this framework to a new problem amounts to constructing a differentiable upper bound on the expected solution cost, which then serves as the training loss.
In our setting, each augmenting edge is one such binary variable.
Following this approach, we derive such a bound $\mathcal{L}$ below for the unweighted case, and then extend it to the weighted case.

Let \(p_j\) denote the probability that the model assigns to the \(j\)-th augmenting edge being included in the solution.
We consider the following procedure: independently sample each augmenting edge \(j\) with probability \(p_j\) (Bernoulli sampling), and then run a deterministic completion routine that adds edges to cover any bridges that remain uncovered after sampling.
Let random variable \(W\) denote the number of sampled edges in the procedure.
In the completion phase, let random variable \(B\) denote the number of bridges that remain uncovered after sampling.
Since each newly added augmenting edge covers one or more bridges, \(B\) is an upper bound on the number of augmenting edges that the completion routine will add.
Therefore, random variable \(F := W + B\) upper bounds the solution value returned by the sampling+completion procedure.
By linearity of expectation:
\[
\mathbb{E}[F] = \mathbb{E}[W] + \mathbb{E}[B], \quad \text{with} \quad \mathbb{E}[W] = \sum_j p_j.
\]
To compute \(\mathbb{E}[B]\), let random variable \(X_i\) be 1 if bridge \(i\) remains uncovered, and 0 otherwise. Then \(B = \sum_i X_i\) and:
\[
\mathbb{E}[B] = \sum_i \mathbb{E}[X_i] = \sum_i \prod_{j \in S_i} (1 - p_j),
\]
where \(S_i\) is the set of edges covering bridge \(i\).
The resulting differentiable loss function is:
\[
\mathcal{L} = \sum_j p_j + \sum_i \prod_{j \in S_i} (1 - p_j),
\]
corresponding to the expected number of sampled edges plus the expected number of uncovered bridges.

This derivation extends to the weighted case by the same sample-then-complete argument.
The expected sampling cost becomes \(\sum_j p_j\, w_j\), accounting for edge weights.
For the completion cost, each uncovered bridge~\(i\) is covered by adding one edge from~\(S_i\);
to ensure the upper-bound property is retained, we replace this cost with \(\max_{j \in S_i} w_j\), the most expensive option in~\(S_i\).
The weighted loss is therefore:
\[
\mathcal{L} = \sum_j p_j\, w_j + \sum_i \Bigl(\max_{j \in S_i} w_j\Bigr) \prod_{j \in S_i} (1 - p_j).
\]

\subsection{Model Validation and Solution Construction}
We now integrate different solution construction heuristics with the augmenting edge probabilities obtained by the model.
Model validation for a considered ML-guided heuristic is performed by 
measuring its performance metrics (e.g., optimality gap) on a validation set of problem instances.
We begin with Useful Selection, which serves to evaluate whether the predicted edge probabilities carry useful structural signal.
We then use those same probabilities to guide stronger construction heuristics, namely ML-GC and ML-GC-R.

  \subsubsection{Useful Selection}
  We define \textit{Useful Selection} as the selection criterion that adds a considered augmenting edge to the solution if it covers at least one yet-uncovered bridge. 
  This is a weaker requirement than GC, which always selects the edge covering the most bridges.

\textbf{Uniform Useful Selection.} 
The simplest baseline: at each step, uniformly select an edge among those that still cover at least one uncovered bridge.

\textbf{ML-Ranked Useful Selection.} 
A trained model assigns a probability to each augmenting edge. 
We then sort the edges in descending order of probability and scan them in that order, 
adding each edge that still covers at least one uncovered bridge.
This heuristic was motivated by an end-to-end intuition, but in strict terms it is still a hybrid method: 
it largely follows the model's predicted ranking, while adding only a minimal utility check during construction.

In our experiments, ML-Ranked Useful Selection consistently outperformed Uniform Useful Selection.
Although it underperforms the stronger GC heuristic on most out-of-distribution instances, it remains an important validation result: it shows that the model learns meaningful structural patterns from data alone and can outperform basic heuristics even without being tightly integrated with a stronger construction rule.
This motivated us to combine learned probabilities with the stronger GC heuristic in the ML-guided heuristic approach (ML-GC).

\subsubsection{ML-Guided Greedy Cover: ML-GC and ML-GC-R}
Standard GC selects the augmenting edge with maximum residual coverage.
ML-GC modifies this rule by selecting the edge maximizing
\[
p_i \times \mathrm{coverage}(i),
\]
where \(p_i\) is the probability assigned to edge~\(i\) by the trained model.
The probabilities are computed once before construction begins and remain fixed throughout.
Thus, the greedy rule still favors edges that cover many uncovered bridges, but it is biased toward edges the model considers more promising.
ML-GC-R uses the same score within the GC-R framework, combining learned guidance with the reductions described in Section~\ref{sec:gcr-heuristic}.

\subsection{Per-Instance Optimization}
\label{chap:Per-instance optimization}

Following Section~\ref{chap:Unsupervised learning}, we employ gradient-based optimization directly on individual problem instances at test time---a strategy often referred to in neural combinatorial optimization as active search \cite{bello2016neural,hottung2021efficient}.
The goal of optimization is to make a controlled refinement of the model's predictions for the specific instance at hand rather than destabilizing the established solution guidance with big updates.
Starting from the trained model, we perform $i$ Adam optimization steps using the unsupervised loss $\mathcal{L}$ evaluated on a single instance.
We then execute ML-GC-R using the edge probabilities output by the adapted model, denoting this procedure by \textbf{ML-GC-R-$i$}.
Importantly, more optimization steps do not always yield a better solution: the optimality gap can fluctuate across steps, and the best solution may be obtained at an intermediate step rather than the final one.
To account for this, we define \textbf{0--$k$ step optimization} as running ML-GC-R-$i$ for all $i = 0, 1, \ldots, k$ and returning the solution with the smallest objective value.
This approach offers a principled trade-off between solution quality and computational resources: one can choose $k$ based on the available time budget.

The rationale for using Adam is that it makes the optimization largely insensitive to the overall scale of the loss function, which grows with instance size as per Section~\ref{chap:Unsupervised learning}.
We use a learning rate of $\min\!\left\{10^{-3}, \frac{1}{|E|}\right\}$, where $|E|$ is the number of augmenting edges in the instance.
The $1/|E|$ factor makes updates more conservative as the graph size increases, where each parameter update affects more edge probabilities.
The upper bound of $10^{-3}$ was chosen empirically, as larger learning rates were generally too aggressive for Adam during fine-tuning and tended to destabilize optimization.

\subsection{Complexity Analysis}
\label{sec:complexity}

We analyze the computational complexity of introducing the neural network guidance into the heuristic framework.
While inference is typically accelerated by highly parallel GPU pipelines in practice, we provide a strict operation count for theoretical transparency.
Let $N$ be the number of nodes, $E$ the number of augmenting edges, $L$ the number of GNN layers, $P$ the number of link-predictor layers, and $H$ the hidden dimension size.

\textbf{Inference complexity.}
The GNN runs on the original instance graph, which contains the $N-1$ tree edges and the $E$ augmenting edges, hence $O(N+E)$ edges in total.
In our architecture, each GraphSAGE layer applies two dense sub-steps on $2H$-dimensional concatenated inputs: the message MLP costs $O(H^2)$ per propagated edge, and the update MLP costs $O(H^2)$ per node, together giving $O(H^2(N+E))$ per layer and $O(L \cdot H^2 (N+E))$ over the $L$-layer encoder.
The link predictor scores all augmenting edges with a $P$-layer MLP that operates on the $4H$-dimensional concatenated pairwise representation and has hidden layer widths of $O(H)$, adding $O(P \cdot E \cdot H^2)$ time.
Thus, the total inference complexity is
\[
O(L \cdot H^2 (N+E) + P \cdot E \cdot H^2).
\]
Because the network architecture is fixed ($L=3$, $P=3$, and $H=64$), all hyperparameter terms act as constants with respect to the problem instance size, yielding a linear graph inference complexity of $O(N+E)$.
Accounting for the concrete dimensions---including the message passing MLP, the update MLP, and the link predictor---evaluating these constant factors yields roughly $10^5$ multiply-accumulate operations per edge.
Inference is asymptotically smaller than both the $O(N \cdot E)$ 
worst-case time of our GC-R implementation and the $O(R \log N)$ time of the faster unweighted GC-R variant described in \hyperref[app:faster-algorithmic-complexity]{the Appendix}.
In practice, however, this constant factor means that on small instances, GNN inference can take longer in absolute terms than the heuristics despite their higher asymptotic complexity. 
As instance size grows, the linear scaling of inference makes it negligible relative to the $O(N \cdot E)$ heuristic cost, and brings its runtime close to that of the faster $O(R \log N)$ GC implementation, consistent with the runtime behavior observed in Section~\ref{sec:runtime-evaluation}.

\textbf{Optimization complexity.}
Computing the unsupervised loss function involves iterating over the $R$ cover relationships between augmenting edges and tree bridges.
A naive implementation would represent these relationships as a dense $(N-1) \times E$ binary matrix requiring $O(N \cdot E)$ memory, which quickly becomes prohibitive for instances with more than tens of thousands of nodes or edges.
We therefore implement a sparse tensor representation storing only the $R$ existing relationships, keeping both the memory footprint and the loss evaluation strictly $O(R)$.
A single step of gradient descent, including the forward and backward passes through the network, takes $O(L \cdot H^2 (N+E) + P \cdot E \cdot H^2 + R)$.
For a fixed number of optimization steps $k$ (e.g., $k=3$), the total optimization overhead is only a constant-factor multiple of this quantity and therefore does not alter the asymptotic complexity class with respect to the instance size.

\section{Experiments}
\label{sec:experiments}

In this section, we empirically evaluate the performance of our proposed learned components and heuristic frameworks. We first describe the diverse graph distributions used for training and testing. We then analyze the performance of ML-Ranked Useful Selection against baselines, followed by a comprehensive evaluation of the ML-GC and ML-GC-R algorithms. Finally, we demonstrate the model's adaptability to target topologies, evaluate the benefits of per-instance optimization, and scale our approach to large problem instances.
Unless otherwise stated, all reported optimality gaps are averaged over all instances in the respective test set.
All experiments, including training, inference, and exact solving, were conducted on a machine equipped with an AMD Ryzen 9 5900HX CPU, 32 GB of RAM, and an NVIDIA GeForce RTX 3080 Laptop GPU. 

\subsection{Training Data}
\label{training_data}

We generate problem instances by first sampling an undirected graph $G=(V_G,E_G)$ from a chosen graph distribution. If the sampled graph is not 2-edge-connected, it is discarded and resampled. From a valid $G$, we compute a spanning tree $T=(V_G,E_T)$ (in the unweighted setting any spanning tree is also a minimum spanning tree). The tree edges $E_T$ define the initial graph to be augmented, while the remaining edges $E = E_G \setminus E_T$ form the set of available augmenting edges. We have used the following graph types.

\begin{figure}[!htbp]
  \centering
  \includegraphics[width=0.48\linewidth]{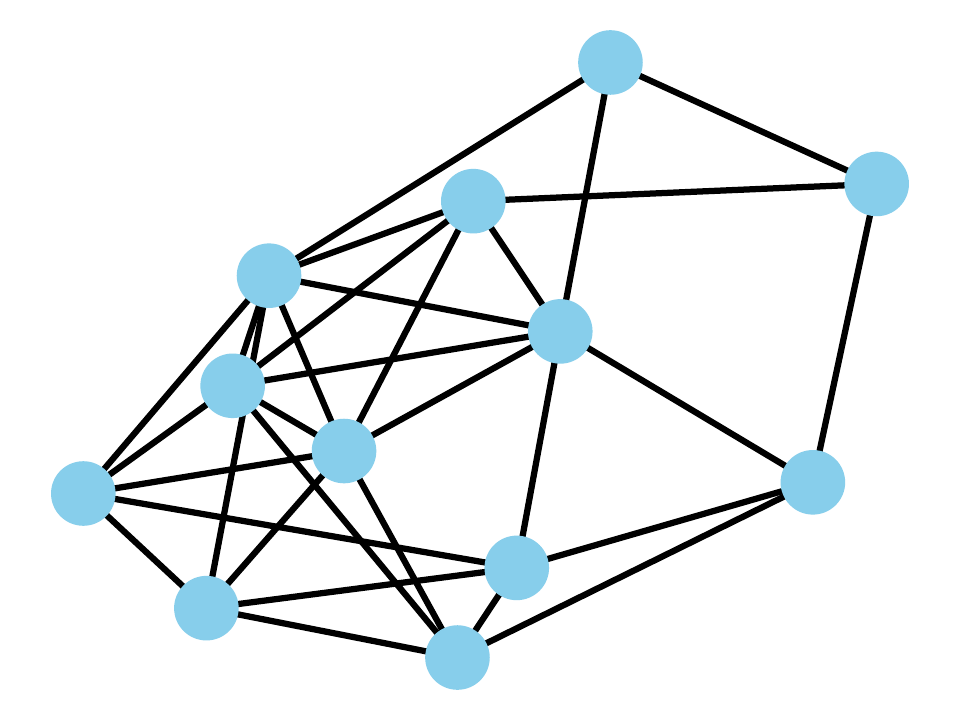}\hfill
  \includegraphics[width=0.48\linewidth]{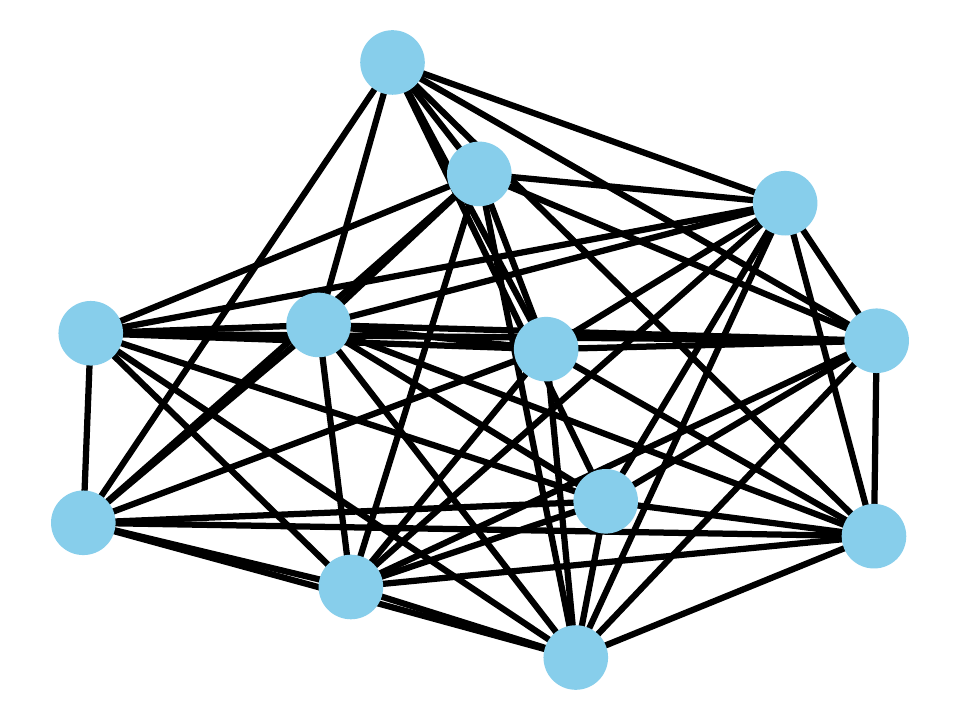}
  \caption{Examples of uniform random graphs: sparse (\textit{unif-0.4}) and dense (\textit{unif-0.85}).}
  \label{fig:unif_examples}
\end{figure}

\textbf{Uniform random graphs (\textit{unif-$p$}).}
We sample graphs according to the Erd\H{o}s--R\'enyi model $G(n,p)$: for each unordered pair of nodes $(i,j)$, an edge is included independently with probability $p$.
The parameter $p$ controls the density and must be chosen as a function of $n$ to obtain a reasonable rate of 2-edge-connected samples.
Representative sparse and dense instances are shown in Fig.~\ref{fig:unif_examples}.

\begin{figure}[!htbp]
  \centering
  \includegraphics[width=0.62\linewidth]{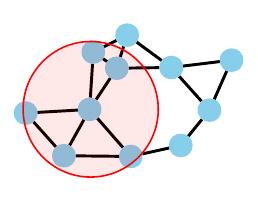}
  \caption{Example of a Euclidean graph; node positions correspond to their sampled 2D coordinates. The red circle illustrates the neighborhood induced by radius $f$.}
  \label{fig:euc_example}
\end{figure}

\textbf{Euclidean (random geometric) graphs (\textit{euc-$f$}).}
Each node is assigned a random point in the 2D square $[0,10000]\times[0,10000]$. An edge between nodes $i$ and $j$ exists iff their Euclidean distance is at most $f$,
\[
\sqrt{(x_i-x_j)^2 + (y_i-y_j)^2} \le f.
\]
This distribution models locality-driven connectivity where edges primarily connect spatially close nodes.
An example instance with the induced neighborhood radius is shown in Fig.~\ref{fig:euc_example}.

\begin{figure}[!htbp]
  \centering
  \includegraphics[width=0.65\linewidth]{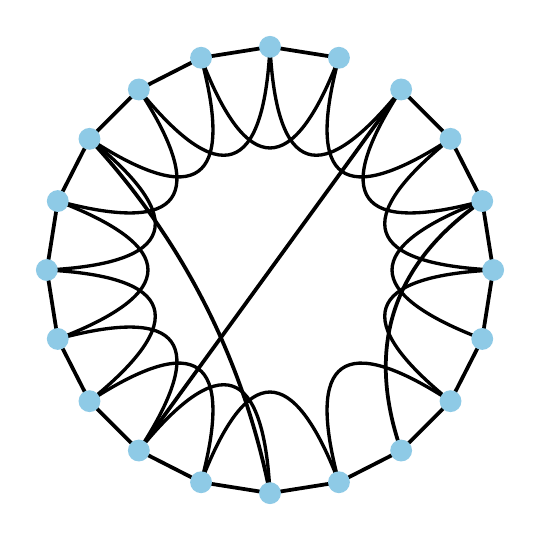}
  \caption{Example of a small-world graph.}
  \label{fig:sw_example}
\end{figure}

\textbf{Small-world graphs (\textit{sw-$d$-$p$}).}
We use a Watts--Strogatz-style construction \cite{smallworld}.
Starting from a ring, each of the $n$ nodes is connected to $\lfloor dn \rfloor$ nearest neighbors (half on each side).
Each edge is then rewired with probability $p$ by reconnecting one endpoint to a uniformly chosen node, avoiding self-loops and duplicate edges.
Increasing $p$ introduces long-range connections, reducing typical shortest-path lengths while largely preserving local clustering.
This distribution is included to capture graphs with mixed local and global structure.
Fig.~\ref{fig:sw_example} shows an example of a small-world graph generated by this construction.

\begin{figure}[!htbp]
  \centering
  \includegraphics[width=0.65\linewidth]{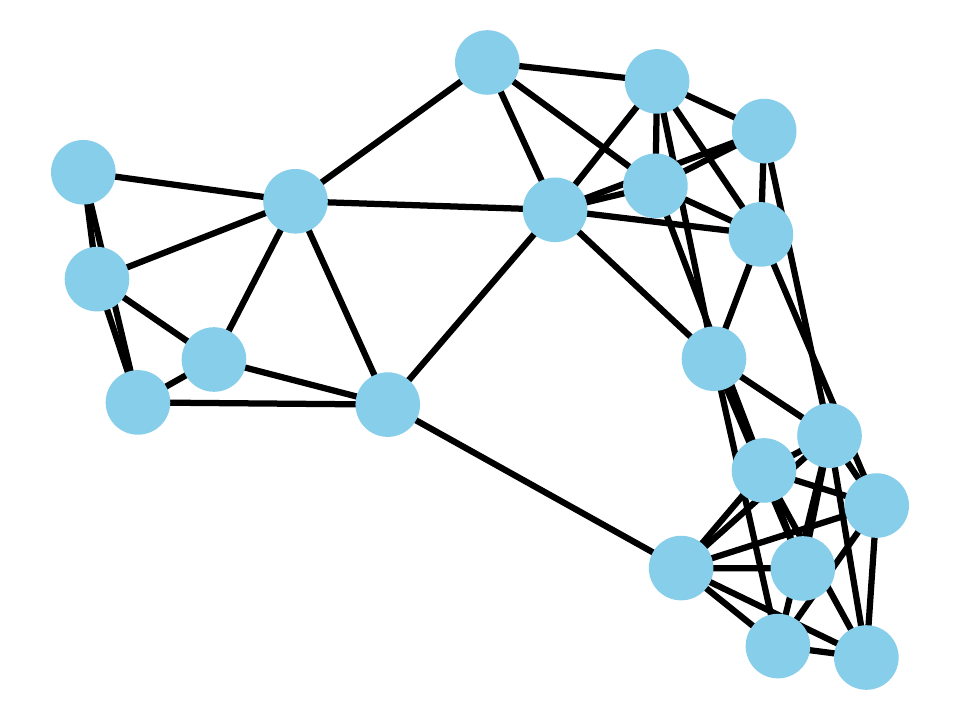}
  \caption{Example SBM graph (\textit{sbm-3-0.75-0.055}) exhibiting three visible communities.}
  \label{fig:sbm_example}
\end{figure}

\textbf{Stochastic block model (\textit{sbm-$b$-$p_{\text{in}}$-$p_{\text{out}}$}).}
Nodes are partitioned into $b$ blocks of sizes $\lfloor n/b \rfloor$ or $\lfloor n/b \rfloor + 1$. Edges between nodes within the same block are sampled with probability $p_{\text{in}}$, while edges across different blocks are sampled with probability $p_{\text{out}}$, typically with $p_{\text{in}} > p_{\text{out}}$. This yields graphs with pronounced community structure, as illustrated in Fig.~\ref{fig:sbm_example}.

\begin{figure}[!htbp]
  \centering
  \includegraphics[width=0.46\linewidth]{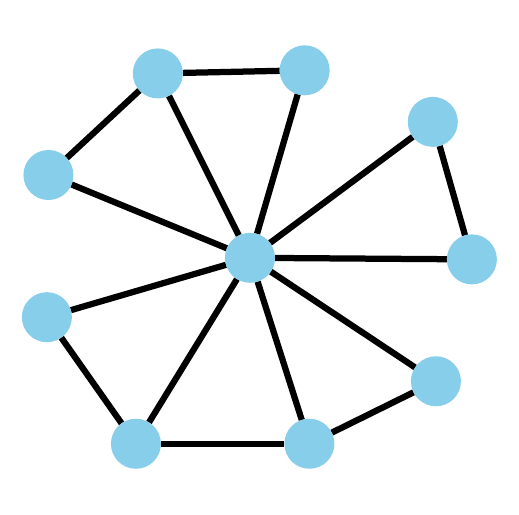}
  \caption{Example of a star graph: the hub connects to all nodes, while cycle edges among peripheral nodes are sampled with probability $p$.}
  \label{fig:star_example}
\end{figure}

\textbf{Star graphs (\textit{star-$p$}).}
A designated central node is connected to all other nodes. The remaining (peripheral) nodes are arranged on a cycle, and each cycle edge between consecutive peripheral nodes is included independently with probability $p$. This family serves as a stress-test distribution due to its high centralization and symmetry; an example is shown in Fig.~\ref{fig:star_example}.

\subsection{Training and Evaluation Setup}
Unless stated otherwise, the models evaluated in the following experiments were trained on 5{,}000 \textit{unif-n30-p0.3} problem instances, 
and validated on a held-out set of several hundred instances from the same distribution.

At the end of each training epoch, we applied the model's designated solution construction heuristic to this validation set and retained the checkpoint that achieved the lowest average optimality gap. 
For these \textit{unif-n30-p0.3} training runs, we used the Adam optimizer with learning rate $2 \cdot 10^{-3}$, weight decay coefficient $10^{-4}$, batch size 1024 and 100 epochs.
Due to the lightweight nature of the model, training required approximately 2--3 minutes in total.
Although further optimization of the implementation could reduce runtime, the current setup was sufficiently fast for our purposes.

For evaluation, we generated between 300 and 400 test instances per graph distribution at small scales (up to 50 nodes), for which SCIP typically finds optimal solutions in milliseconds.
However, as graph sizes increase, solving to optimality becomes increasingly time-consuming---requiring approximately one hour for the largest graphs where optimal solutions were obtained.
Consequently, we progressively reduce the number of test instances per distribution, from several hundred at the smallest sizes down to a single instance for the largest graphs.
On distributions where more than one instance was tested,
 the standard errors around the reported average optimality gaps were consistently small relative to the margins between heuristics,
 indicating that observed differences reflect genuine performance distinctions rather than sampling variance.
For visual clarity, standard errors were omitted from the tables.
The same set of smaller test instances is reused across multiple evaluations (Sections~\ref{useful_selection_experiments},~\ref{sec:small_eval}, and~\ref{sec:per_instance_optim}).

In all result tables, the best value in each row is shown in \textbf{bold}, and the second-best in \textit{italics}; ties for the best are shown in \textbf{bold}. In tables evaluating test-time optimization, entries are colored in \textcolor{blue}{blue} when test-time optimization improves upon the corresponding unoptimized result.

\subsection{Training and Evaluation of ML-Ranked Useful Selection}
\label{useful_selection_experiments}

\begin{figure}[!htbp]
\centering
\includegraphics[width=\columnwidth, height=6cm]{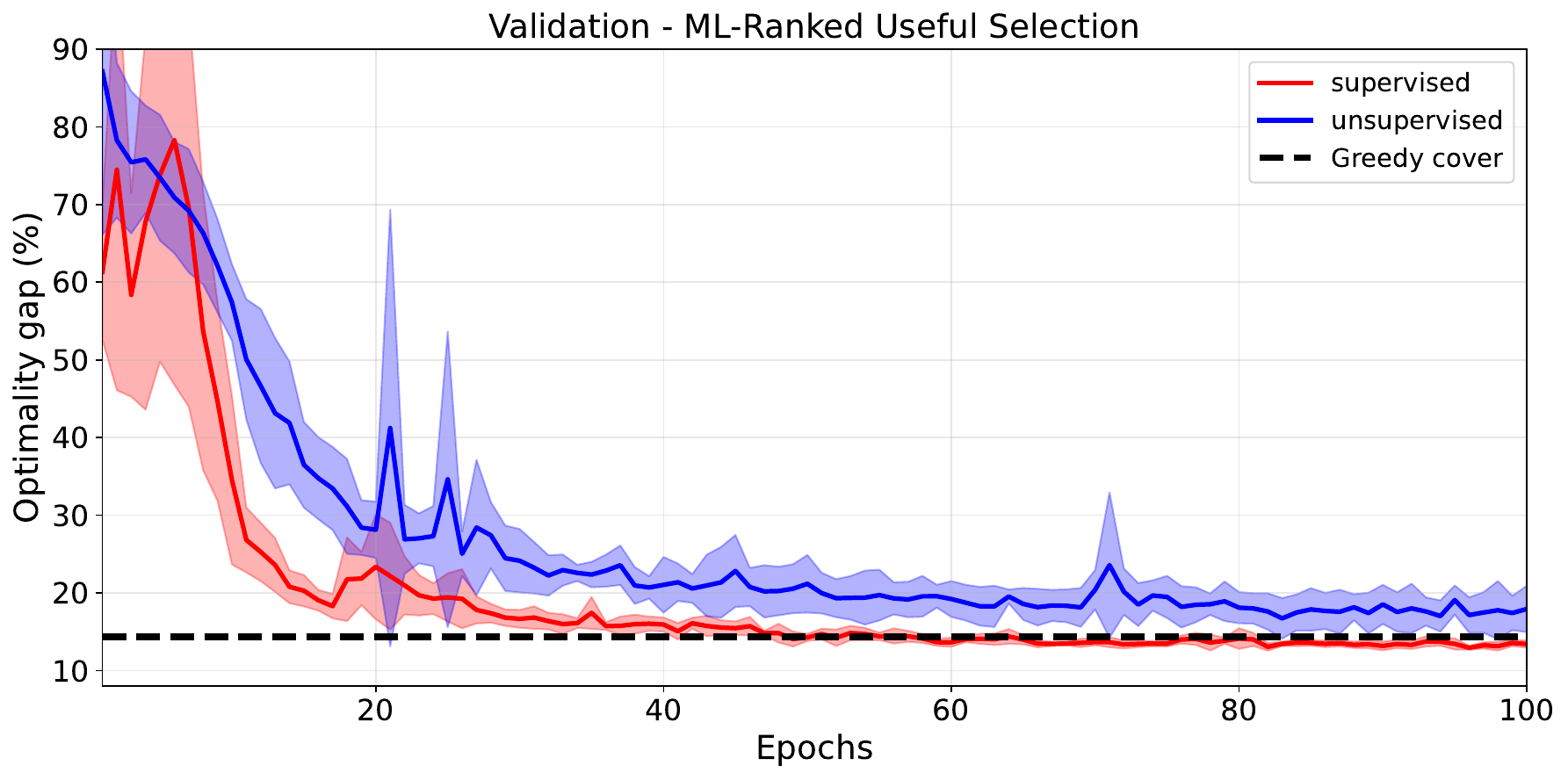}
\caption{Validation curves comparing supervised and unsupervised training paradigms for the ML-Ranked Useful Selection approach on the \textit{unif-n30-p0.3} dataset. The supervised approach converges to a lower optimality gap.}
\label{validation_useful}
\end{figure}

We compare supervised and unsupervised training paradigms for ML-Ranked Useful Selection.
In this experiment, ML-Ranked Useful Selection itself is used for validation.
The validation results are shown in Fig.~\ref{validation_useful}.
For this solution construction scheme, supervised learning achieves the lowest optimality gap.

\begin{figure}[!htbp]
\centering
\includegraphics[width=\columnwidth]{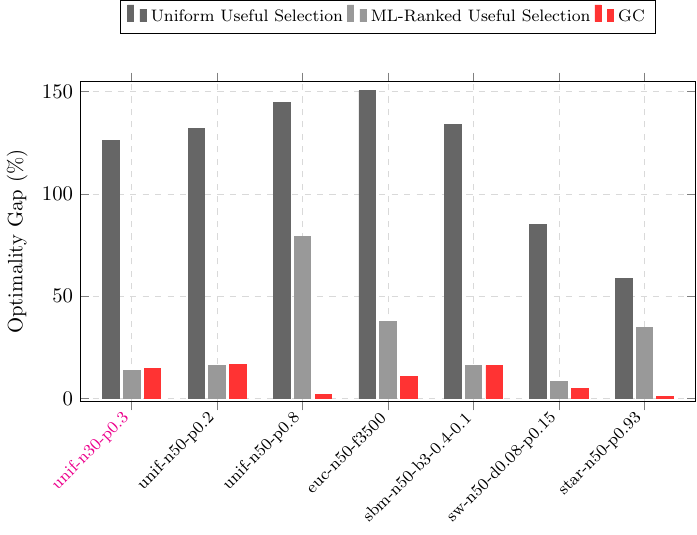}
\caption{Optimality gap comparison across small distributions of graphs between Useful Selection approaches and Greedy Cover.
The model used was \textcolor{magenta}{trained on \textit{unif-n30-p0.3}}.
}
\label{uniform_vs_ML-ranked}
\end{figure}

Fig.~\ref{uniform_vs_ML-ranked} compares the optimality gaps of Uniform Useful Selection, ML-Ranked Useful Selection, and GC across small-graph distributions; the corresponding numerical values are reported in Table~\ref{uniform_vs_ML-ranked_table}.
Notably, ML-Ranked selection actually manages to slightly beat GC on in-distribution \textit{unif-n30-p0.3} and is even slightly better on out-of-distribution \textit{unif-n50-p0.2}.
ML-Ranked Useful Selection consistently and significantly outperforms Uniform Useful Selection across all distributions shown here.
The success of ML-Ranked Useful Selection over Uniform Useful Selection motivated us to try the ML-GC approach.

\begin{table}[!htbp]
\centering
\caption{
    Numerical results of the optimality gaps depicted in Fig.~\ref{uniform_vs_ML-ranked}. (\textbf{Bold}: best, \textit{italic}: second best).
  }
\label{uniform_vs_ML-ranked_table}
\resizebox{\columnwidth}{!}{\input{figures/uniform_vs_ML-ranked/table_body.tex}}
\end{table}

\subsection{Training and Evaluation of ML-GC(-R)}
\label{sec:small_eval}

\begin{figure}[!htbp]
\centering
\includegraphics[width=\columnwidth, height=5cm]{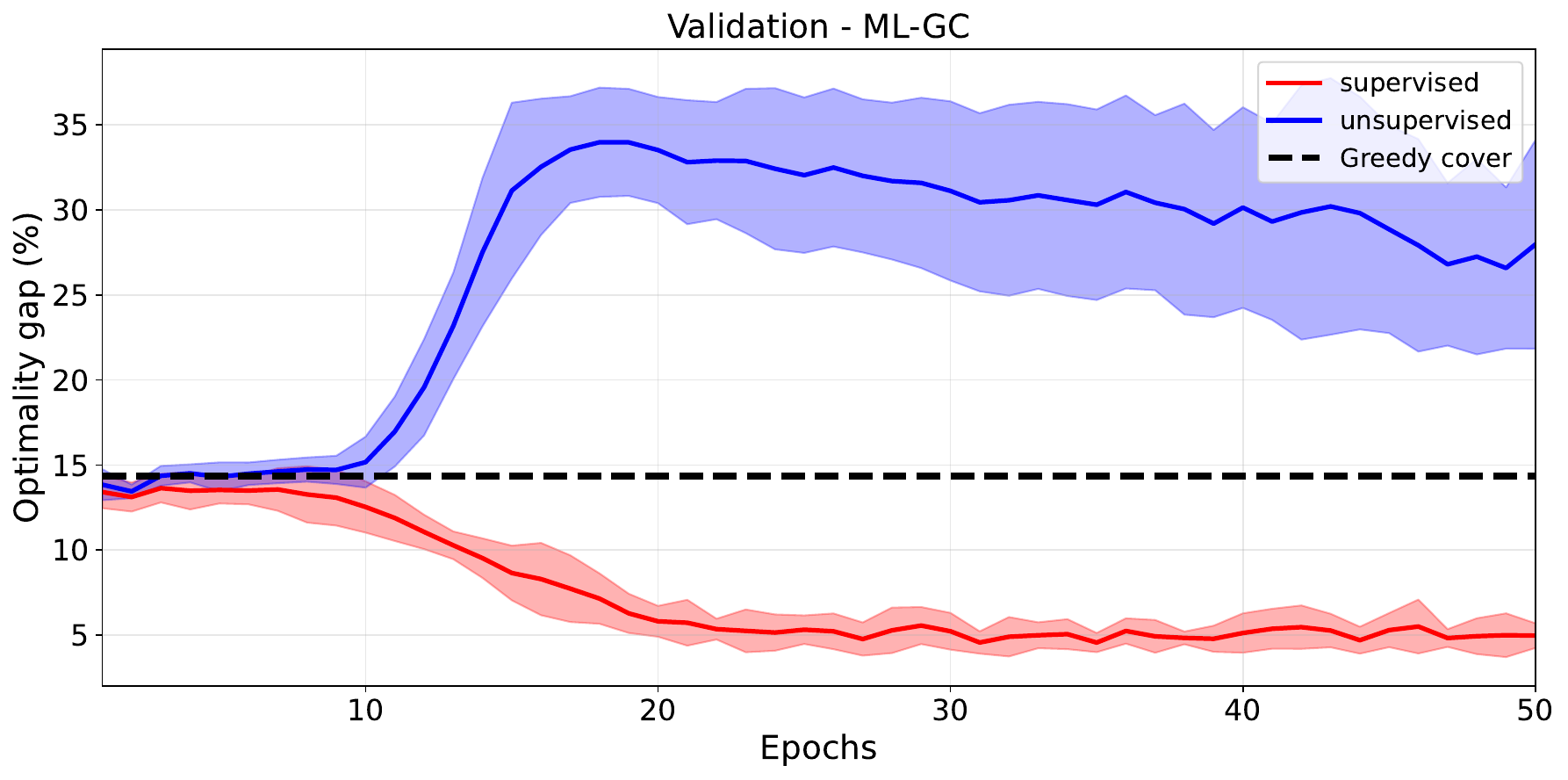}
\caption{Validation curves comparing supervised and unsupervised training paradigms for the ML-GC approach on the \textit{unif-n30-p0.3} dataset. The supervised approach converges to a lower optimality gap.}
\label{validation_ML-GC}
\end{figure}

We next train models for use with the ML-guided approaches based on Greedy Cover, namely ML-GC and ML-GC-R.
In this experiment, ML-GC is used for validation, and the selected checkpoint is applied to both ML-GC and ML-GC-R.
This choice keeps the experimental presentation simpler, 
and is justified by the fact that ML-GC-R is a more thorough version of ML-GC, 
so a model that benefits ML-GC should also benefit ML-GC-R.
Fig.~\ref{validation_ML-GC} shows the validation curves for both supervised and unsupervised training paradigms.
The supervised run achieves a lower optimality gap and its model is therefore selected for further experiments.
Unless stated otherwise, all subsequent results in this and later sections use this supervised model for both ML-GC and ML-GC-R.

\begin{figure}[!htbp]
\centering
\includegraphics[width=1\columnwidth]{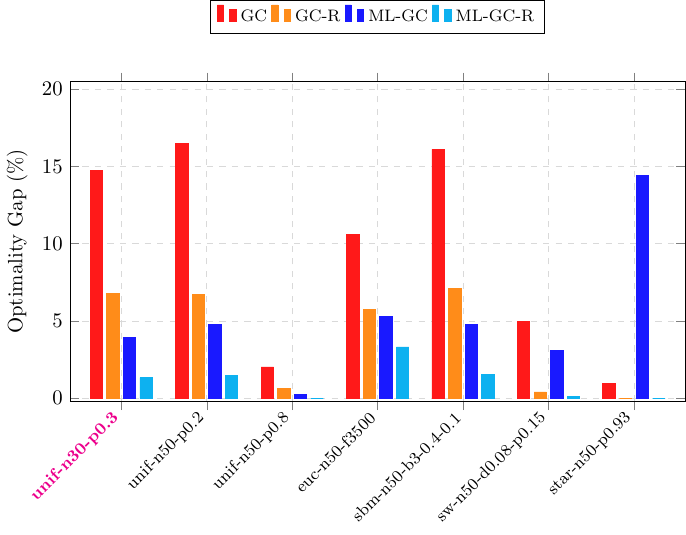}
\caption{Optimality gap comparison across distributions of small graphs
between different Greedy Cover approaches.}
\label{small}
\end{figure}

Test results across the distributions of small graphs are shown in Fig.~\ref{small}, 
with the corresponding numerical values reported in Table~\ref{small_table}.

\begin{table}[!htbp]
\centering
\caption{
Numerical results of the optimality gaps depicted in Fig.~\ref{small}.
}
\label{small_table}
\resizebox{\columnwidth}{!}{\input{figures/small/table_body.tex}}
\end{table}

We also experimented with performing inference using the model after the initial structural reductions, but this resulted in worse performance compared to obtaining the edge probabilities beforehand.
This is likely because the model was trained on unreduced graphs and is therefore better calibrated for assigning probabilities in that setting; additionally, the unreduced graph retains more edges, which may provide richer message-passing paths across GNN layers.

Overall, these results confirm that the model successfully learns to assign meaningful importance scores to augmenting edges.

\subsection{Adaptation to Distributions of Interest}

While GC-R and ML-GC-R alone already solve the \textit{star} distribution to optimality purely through prior structural reductions,
we observe in Fig.~\ref{small} that the underlying ML scheme (ML-GC) trained on \textit{unif-n30-p0.3} performs poorly on the highly centralized and symmetric \textit{star} distribution.
We now show that the aforementioned performance drop is not an architectural limitation of our edge-aware GraphSAGE model, 
but rather a typical out-of-distribution effect that is readily resolved once the model is trained on the target topology.

We train a new model on a modest dataset of approximately 2,500 \textit{star-n200-p1.0} instances. 
Validation was done on \textit{star-p1.0} instances ranging from 50 to 5000 nodes to promote size generalization. 
The test results, presented in Table~\ref{star}, illustrate that the adapted model provides highly effective guidance.

\begin{table}[!htbp]
\centering
\caption{
Optimality gap across star graph distributions of different sizes for a \textcolor{darkyellow}{model trained on \textit{star-n200-p1.0}}. 
GC-R and ML-GC-R are omitted as they achieve 0\% optimality gap on all star distributions via structural reductions alone.
}
\label{star}
\resizebox{0.67\columnwidth}{!}{\input{figures/star/table_body.tex}}
\end{table}

These results emphasize two vital characteristics of our approach. 
First, they reinforce the property of size generalization, confirming that a model trained on small graphs (200 nodes) can guide the heuristic on graphs orders of magnitude larger. 
Second, they demonstrate that domain-specific retraining is a reliable strategy for overcoming performance drops on challenging, out-of-distribution topologies. 
Additionally, even if a generalist model performs adequately, specializing it on a distribution of interest can further reduce the optimality gap.

\subsection{Evaluation of Per-Instance Optimization}
\label{sec:per_instance_optim}
We apply the per-instance optimization procedure defined in Section~\ref{chap:Per-instance optimization} using the model trained on \textit{unif-n30-p0.3} from previous experiments as the starting point.
In our experiments, we use 0--3 step optimization ($k=3$), which provides a good trade-off between solution quality and runtime.
We observed that each optimization step took 3--5 times as long as a single neural network forward pass,
confirming its practicality.
The effect of per-instance optimization relative to ML-GC-R, the strongest non-optimized method, is shown in Table~\ref{small_optim}.

\begin{table}[!htbp]
\centering
\caption{
Effect of 0--3 step per-instance optimization relative to ML-GC-R on small benchmark instances.
Optimization cells that improve upon ML-GC-R are colored in \textcolor{blue}{blue}.
}
\label{small_optim}
\resizebox{0.83\columnwidth}{!}{\input{figures/small_optim/table_body.tex}}
\end{table}

\subsection{Large Instances}
\label{sec:large_instances}
Using the same model trained on \textit{unif-n30-p0.3}, Table~\ref{large} reports results on large-scale instances where the optimal solution is known, expressed as optimality gap (\%).
For distributions where SCIP could not determine the optimal solution within a reasonable time limit, 
Table~\ref{large_numbers} instead reports absolute solution sizes.

\begin{table}[!htbp]
\centering
\caption{
Optimality gap performance on large-scale instances where the optimal solution is known.
}
\label{large}
\resizebox{\columnwidth}{!}{\input{figures/large/table_body.tex}}
\end{table}

\begin{table}[!htbp]
\centering
\caption{
Solution size comparison on large-scale instances where SCIP could not determine the optimal solution within a reasonable time limit.
For instances with more than 100,000 nodes, we switch to ML-GC with the $O(R \log N)$ implementation.
\textit{OOM}: Out of memory.
}
\label{large_numbers}
\resizebox{\columnwidth}{!}{\input{figures/large/numbers_table_body.tex}}
\end{table}

For those unknown-optimum instances with more than 100,000 nodes, we switch to the $O(R \log N)$ ML-GC implementation, as ML-GC-R's $O(N \cdot E)$ implementation could not be executed within a reasonable time frame.
For large-scale instances comprising millions of nodes and edges,
the memory requirement of the underlying set covering formulation becomes prohibitive, 
thereby limiting the maximum instance size that can be evaluated.
For the largest instance, 
\textit{sw-n5e6-d(12e-7)-p0.05}, 
available memory was barely sufficient for ML-GC, 
and the additional memory required by the subsequent per-instance optimization step, 
though still asymptotically $O(R)$, exceeded the remaining capacity.

\subsection{Runtime Evaluation}
\label{sec:runtime-evaluation}

For NP-hard problems, runtime is not a secondary concern---it is the primary justification for heuristics.
If a heuristic is slower than a general-purpose solver at finding a solution of comparable quality, it has no practical advantage regardless of how elegant its construction.
It is therefore standard practice in heuristic combinatorial optimization to benchmark against a general-purpose integer programming solver, and that is the comparison we provide here.

To make this comparison solution-quality aware, we report the \textit{SCIP match time}: the time required for SCIP to find a solution matching or improving upon the heuristic's solution.
A \textit{timeout} is declared if SCIP has not found such a solution after 3600 seconds, while \textit{Out of memory (OOM)} indicates that SCIP terminated due to memory exhaustion.
All runtimes were measured using a single computational thread, and the time required to transform the problem into a set covering formulation is included in both the heuristic and SCIP runtimes.
For larger instances, we switch to a faster $O(R \log N)$ implementation of ML-GC instead of the $O(N \cdot E)$ implementation of ML-GC-R.

With this setup, Table~\ref{runtimes} compares the runtimes of ML-GC and ML-GC-R against SCIP on a representative selection of distributions and sizes.

\begin{table}[!htbp]
\centering
\caption{Runtime comparison of single-instance runs of ML-GC/-R and SCIP, including SCIP match time.
For larger instances, we switch to the $O(R \log N)$ implementation of ML-GC.
Instances that appear in both the GC-R (top) and GC (bottom) parts of the table are shown in \textbf{bold}.
}
\label{runtimes}
\resizebox{\columnwidth}{!}{\input{figures/runtimes/table_body.tex}}
\end{table}

Across most tested instances, our heuristics are one to two orders of magnitude faster than SCIP.
For example, on \textit{unif-n5000-p0.1}, ML-GC-R finishes in 24 seconds while SCIP requires nearly an hour.
On some of the largest instances, SCIP either exceeds the 3600-second timeout or terminates due to an out-of-memory (OOM) error.
For the largest instances where the $O(N \cdot E)$ GC-R component dominates, ML-GC-R can become slower than SCIP;
switching to ML-GC restores an advantage of one to two orders of magnitude, though at the cost of some solution quality---since the resulting solution is weaker, SCIP's match time also decreases slightly.

These results also highlight ML-GC and ML-GC-R as promising warm-start heuristics for exact solvers, since they often provide a strong feasible solution long before SCIP can match it.
We do not evaluate this integration here, but the runtime data suggest it could speed up exact search.

The runtime results on distribution instances evaluated both in GC and GC-R mode suggest
that implementing the proposed $O(R \log N)$ version of unweighted GC-R summarized in Section~\ref{sec:faster-algorithmic-complexity} and detailed in \hyperref[app:faster-algorithmic-complexity]{the Appendix} 
would likely yield significant runtime improvements.

We note that direct wall-clock comparisons are slightly nuanced in absolute terms, as
implementation quality varies and our heuristic, the neural network inference, and integer programming are all parallelizable.
However, since all of these components can benefit from parallelization, the relative performance advantage remains robust.
As long as the methods are evaluated under equivalent computational conditions---whether all single-threaded as in our experiments, or all suitably parallelized---the observed runtime gaps are large enough that the qualitative conclusion is unlikely to change.

\subsection{Weighted Instances}
\label{sec:weighted}

We evaluated our approaches on weighted instances as well. 
These test instances were created using the exact same distributions and generation procedures as the unweighted ones (described in Section~\ref{training_data}), 
with the only difference being that each augmenting edge was assigned a random integer weight uniformly sampled from the interval $[1, 10000]$.

The purpose of this section is not to provide a fully optimized ML pipeline for weighted instances. Instead, we aim to demonstrate that a dedicated ML pipeline would likely be highly effective, given that even a naive zero-shot transfer of a model trained solely on unweighted data already provides useful guidance.
For simplicity, we directly reused the exact same model trained on the unweighted \textit{unif-n30-p0.3} instances from our previous experiments. 
Naively multiplying its probabilities with the coverage proved too disruptive to the heuristic, 
probably because the model, 
having been trained on unweighted data and lacking any notion of edge weight, 
placed too much emphasis on structural patterns and thus overwhelmed the importance of cost.
Therefore, we found it more effective to have the model merely ``nudge'' the edge selection by scoring candidate edges with $p_i^{0.9} \times \mathrm{coverage}(i)$, 
where the exponent $0.9$ was determined empirically.
We denote these modified heuristics as ML-GC-w and ML-GC-R-w.

Table~\ref{tab:weighted_instances} shows the optimality gap performance across several weighted distributions.
We find that the model's guidance remains largely effective in the weighted setting, struggling only with the star distribution as seen in the unweighted evaluation.
Structural reductions also remain highly effective overall.
While reductions substantially improve results on the star distribution, they no longer reduce it all the way to optimality as they do in the unweighted case.
This occurs because some subset edges that would otherwise be pruned survive if they are cheaper than their supersets,
impeding the reduction process and leaving edges for the greedy heuristic to consider.

\begin{table}[!htbp]
\centering
\caption{Optimality gap comparison across distributions of weighted graphs, where each augmenting edge is assigned a random integer weight between $1$ and $10,000$.}
\label{tab:weighted_instances}
\resizebox{\columnwidth}{!}{\input{figures/weighted/table_body.tex}}
\end{table}

\section{Conclusions}
\label{sec:conclusions}

To the best of our knowledge, this work represents the first application of machine learning to the 2-Edge-Connectivity Augmentation problem. We generated problem instances from structurally and size-wise diverse distributions to enable robust evaluation of potential solutions. As our machine learning model, we employed GNNs, which inherently possess favorable inductive biases for graph-structured data. We carefully adapted the neural network architecture and graph representations to this specific problem and provided general considerations regarding model expressiveness. Notably, competitive results were achieved using only several thousand training examples for each learning paradigm, demonstrating the sample efficiency of our approach.

We compared edge selection based on descending probability rankings from our model (\textit{ML-Ranked Useful Selection}) against a baseline that uniformly selects edges (\textit{Uniform Useful Selection}). 
Both approaches only select an augmenting edge if it covers at least one additional uncovered tree edge. 
ML-Ranked Useful Selection consistently outperformed Uniform Useful Selection, 
which is an important result in itself: it demonstrates the capacity of neural networks, 
and specifically GNNs, 
to learn valuable structural patterns from data alone and surpass basic heuristics.

We further employed the GNN outputs as soft guidance for the existing \textit{GC} heuristic, which we termed ML-GC.
Inspired by and theoretically grounded in \cite{erdos}, we derived an unsupervised loss function that serves both as the training objective in the unsupervised setting and as the basis for gradient-based per-instance optimization.
For neural network training, we employed both supervised and unsupervised learning paradigms, concluding that supervised learning yields superior performance for the ML-GC approach.

The ML-guided heuristics provide high-quality solutions with rapid computation time, making the approach practical for real-world applications.
Across both Useful Selection and Greedy Cover-based heuristics, the learned edge scores consistently provide useful guidance, suggesting that they could also benefit other heuristics or approximation algorithms for this problem.
Since our heuristic solutions achieve low optimality gaps well before SCIP finds comparable ones on its own, they can serve as an effective warm start to accelerate exact solvers when provably optimal solutions are required.

Remarkably, these results were achieved on instances substantially different in both size and structure from those encountered during model training, indicating strong generalization properties of the proposed approaches. 
The theoretical literature characterizes both limitations and conditional guarantees for GNN cross-size transfer: Yehudai et al.~\cite{yehudai2021local} show that generalization may fail when larger test graphs contain local structures absent from the training distribution, whereas recent work by Levin et al.~\cite{levin2025transferring} derives conditional size-generalization bounds under non-trivial assumptions on the data-generating process and model transferability. 

A natural direction for future work is the implementation and evaluation of the proposed $O(R \log N)$ variants of GC-R that scale closer to the size of the underlying set covering problem, which could make them significantly faster on most types of instances. 
Substantial room remains for architectural improvements and feature engineering of both edge and node representations. 

\appendices
\section{Proposed Faster Algorithms for GC and GC-R}
\label{app:faster-algorithmic-complexity}

We now present iterative improvements to the complexities of GC and GC-R.
Wherever $O(\log R)$ complexity appears, we simplify it to $O(\log N)$, since $R \leq N \cdot E \leq N^3$ and thus $O(\log R) = O(\log N)$.
All of the following schemes use $O(R)$ memory. 

For both weighted and unweighted GC-R, chain contraction and preliminary subset removal can be performed more efficiently.
Chain contraction takes $O(R)$ total time: an initial sweep contracts existing chains, and each removed augmenting edge prompts a check at its endpoints for newly contractible chains.
Updating the augmenting edges covering each contracted bridge accounts for $O(R)$ work overall.
Preliminary subset removal can be performed in $O(R + N^2)$ total time by precomputing which tree paths are incident to or pass through each node in $O(R)$ time, and then running the node-incident subset removal subroutine from each node in $O(N)$ time.

\subsection{Unweighted GC in $O(R)$ Time}
The conversion to set cover takes $O(R)$ time, as shown in the conversion to set cover phase of Algorithm~\ref{alg:gcr}.
For general unweighted set cover, GC can be implemented in $O(R)$ time \cite{cormen2009introduction} using an array of doubly linked lists with length bounded by the number of elements to be covered ($N-1$ bridges in our setting).
Each augmenting edge is placed in the list corresponding to its residual coverage.
Whenever an edge's residual coverage drops, it is moved to the adjacent lower list in $O(1)$ time, while the maximum is tracked in $O(1)$ amortized time via a pointer to the highest non-empty list.

\subsection{Weighted GC in $O(R \log N)$ Time}
Because coverage scores in weighted GC are real-valued (rather than bounded integers), the array-of-lists structure cannot be used.
Instead, augmenting edges are maintained in a priority queue keyed by their current weighted residual coverage score.
Whenever a bridge is covered, the scores of all incident augmenting edges are updated in the queue.
Since each bridge-edge incidence causes at most one score update across the entire algorithm, there are at most $R$ updates in total.
Each update takes $O(\log E) = O(\log N)$ time, yielding an overall running time of $O(R \log N)$.

\subsection{Unweighted GC-R in $O(R + N^2)$ Time}
We now speed up dynamic subset removal throughout the contraction process.
For each node in the tree, we track the remote endpoints of all augmenting edges whose tree paths are incident to or pass through that node.
A Union-Find data structure over the tree nodes is maintained across contractions so that any stored original endpoint is always mapped to the current node representing it.
To manage endpoint tracking efficiently, each node maintains two structures:
\begin{itemize}
    \item \textit{Superset list:} Stores pairs $(v, c)$ with distinct $v$, where $v$ is a remote endpoint node and $c$ is the count of active paths reaching $v$.
    \item \textit{Lazy removal list:} Queues endpoints of deleted subset paths whose counts in the node's superset list must be decremented when the node is later processed.
\end{itemize}
Initial population of the superset lists takes $O(R)$ total time, as all path--node incidences are traversed during the conversion to set cover phase.
A single preallocated auxiliary array $A$ of length $N$ (indexed by node identifier) is reused throughout the algorithm to achieve $O(N)$ list merges and $O(1)$ count lookups.

When contracting a forced path, its bridges are contracted one by one. For each bridge, the superset lists of its two nodes are merged using $A$ as follows:
\begin{enumerate}
    \item \textit{Sum endpoint counts:} The endpoint counts from both superset lists are summed into $A$.
    \item \textit{Apply lazy removals:} Pending lazy removals from both endpoints are processed by decrementing the corresponding counts in $A$.
    \item \textit{Discard endpoints on the contracted path:} Any endpoint mapped to the contracted path itself is zeroed out, as paths with both endpoints on the contracted path provide no further coverage.
    \item \textit{Deduplicate bridge-traversing paths:} Augmenting edges that cover the contracted bridge appear in the lists of both endpoints; their remote endpoint counts in $A$ are decremented by one so that each such edge is counted only once in the merged node.
    \item \textit{Construct superset list:} The non-zero entries in $A$ are collected to form the merged node's superset list, and $A$ is then reset to zero for subsequent contractions.
\end{enumerate}
Since at most $N-1$ bridges are contracted across the entire algorithm and constructing the superset list and resetting $A$ takes $O(N)$ time per bridge, merging contributes $O(N^2)$ total time, while iterating over the augmenting edges covering each contracted bridge takes $O(R)$ total time.

Once the forced path has been contracted into a single node, we perform subset checks on trimmed paths with an endpoint at the contracted node, removing any that have become subsets of other augmenting edges. 
This operates analogously to the node-incident subset removal subroutine, but utilizes the superset list for $O(N)$ lookups instead of scanning all $E$ edges, contributing $O(N^2)$ time in total across the algorithm.

Finally, for each removed subset, we add its endpoints to the lazy removal list of every node along its remaining path, which takes $O(R)$ time in total.
The total time for the described algorithm is bounded by $O(R + N^2)$.

\subsection{Weighted GC-R in $O(N^2 + R \log N)$ Time}
Conceptually, the weighted variant can be performed analogously to the unweighted $O(R + N^2)$ scheme, using the same bridge-by-bridge contraction framework and auxiliary array $A$, with a few key differences.

Weighted subset checks require tracking the minimum path cost to each remote endpoint rather than merely counting active paths.
To support this, each entry in a superset list replaces the pair $(v, c)$ with a pair $(v, T_v)$, where $T_v$ is a self-balancing binary search tree (BST) storing the costs of active paths reaching endpoint $v$, and array $A$ stores pointers to these BSTs.
During subset checks, the cheapest path reaching an endpoint $v$ is retrieved in $O(1)$ time by accessing $A[v]$ and inspecting the minimum element of $T_v$, while BST insertions and deletions take $O(\log N)$ time.

Crucially, merging superset lists into $A$ during bridge contractions avoids merging arbitrary BSTs.
We slightly reorder the merge steps: lazy removals, contracted-path endpoints, and bridge-traversing duplicates are first cleaned up in the individual BSTs, in $O(\log N)$ time per operation.
Each bridge-traversing path is deduplicated by deleting, from each of the two nodes, the entry whose remote endpoint lies on the opposite side of the bridge.
Consequently, each merging node's superset list retains only remote endpoints on its own side of the bridge, making the two lists' remaining endpoint sets strictly disjoint.
Their BST pointers can therefore simply be transferred into $A$ in $O(1)$ time per entry without any BST collision.

All BST modifications amortize to $O(R \log N)$ total time across the algorithm.
Specifically, processing lazy removals, discarding endpoints on the contracted path, and deduplicating bridge-traversing paths each occur a constant number of times per path--bridge incidence.
Across all augmenting edges, the total number of BST operations is thus bounded by $O(R)$, contributing $O(R \log N)$ time.
Combined with the $O(N^2)$ time inherited from the unweighted scheme for managing array $A$ and performing subset checks, the overall running time is $O(N^2 + R \log N)$.

\subsection{Unweighted GC-R in $O(R + \min(N^2, R \log N))$ Time}
In this approach, we first perform a depth-first search over the tree from an arbitrary root node to assign start (preorder) and end (postorder) times to each node.
Analogous to superset lists, we maintain for each node a \textit{superset BST}. 
To efficiently handle duplicate values, it stores \textit{(start time, count)} pairs representing endpoints of paths incident to or passing through the node.
For each augmenting edge, let $e_1, e_2, \dots, e_k$ denote the sequence of bridges along its original tree path.
As contractions cover bridges along the path, we explicitly track the first and last uncovered bridges $e_i$, and define their outer endpoints in the original tree as the edge's \textit{active endpoints}.

During contraction, testing whether an incident path is a subset distinguishes whether its remote active endpoint lies on the path from the contracted node toward the root or elsewhere in the original tree, depending on whether the path climbs or descends in tree depth at that endpoint:
\begin{itemize}
    \item \textit{Endpoint on path toward root (climbing):} The path is a subset if the superset BST contains $\ge 2$ elements outside the $[start, end]$ interval of the active endpoint's child leading to the contracted node.
    \item \textit{Endpoint elsewhere (descending):} The path is a subset if the superset BST contains $\ge 2$ elements within the active endpoint's $[start, end]$ interval.
\end{itemize}
At least two elements are required because the path itself is always trivially present.

Following the same bridge-by-bridge contraction framework as the $O(R + N^2)$ scheme, endpoints on the contracted path are discarded and bridge-traversing paths are deduplicated directly in the superset BSTs in $O(\log N)$ time per operation.
For each removed subset, we decrement the counts of its endpoints in the superset BST of every node along its remaining path immediately in $O(\log N)$ time per node, eliminating the need for lazy removal lists.

Preliminary subset removal can be done in $O(R \log N)$ time by applying the so far described BST query and deletion scheme on the original tree.

During each bridge contraction, the superset BSTs of the two nodes joined by the bridge are merged by inserting the smaller BST into the larger one using self-balancing tree merge algorithms \cite{brown1979fast, blelloch2016just}.
These algorithms merge BSTs of sizes $m \le n$ in $O(m \log(1 + n/m))$ time.
By charging $O(\log(1 + n/m))$ to each of the $m$ elements in the smaller BST, an element whose BST grows from size $s_i=m$ to $s_{i+1}=m+n$ pays $\log(1 + n/m) = \log((m+n)/m) = \log(s_{i+1}/s_i)$.
Summing these charges for a single element across all contractions causes the intermediate sizes to cancel out: $\sum \log(s_{i+1}/s_i) = \log(s_{\text{final}}/s_0) \le \log N$.
Since there are $O(R)$ initial path--node incidences distributed across all superset BSTs, the overall merging time is bounded by $O(R \log N)$.

Overall this scheme runs in $O(R \log N)$ time.
Depending on the instance parameters, we choose the faster of this and the $O(R + N^2)$ scheme, yielding an overall running time of $O(R + \min(N^2, R \log N))$.

\section*{Code Availability}
The research code used to produce the results in this paper, including the implementations required to generate the exact datasets used for training and evaluation, is publicly available on GitHub at \url{https://github.com/Weramajstor/gnn-2-edge-connectivity-aug}. 
Some representative data samples are also included in the repository.

\section*{Acknowledgment}
The authors thank Ivan Rep, Filip Vrbanac, and Luka Tuksar for discussions and technical assistance, and acknowledge the support of the Croatian Science Foundation through research project \textit{Neural Combinatorial Optimization for Software Defect Prediction} (IP-2025-02-8486).

\bibliographystyle{IEEEtran}
\bibliography{bibliography}

\newpage

\begin{IEEEbiographynophoto}{Kristijan Verovi\'{c}}
received the M.Sc. degree in computer science from the University of Zagreb Faculty of Electrical Engineering and Computing (UNIZG-FER), Croatia, in 2025.  
Most recently, he worked as a software engineer developing artificial situational awareness systems for Air Traffic Control Officers (ATCO). 
His research interests include the design and analysis of efficient algorithms, combinatorial optimization, and the use of machine learning to improve algorithms.
\end{IEEEbiographynophoto}

\begin{IEEEbiographynophoto}{Adrian Satja Kurdija}
is an assistant professor at the University of Zagreb Faculty of Electrical Engineering and Computing. His research interests include theoretical computer science, recommender systems, and optimization algorithms. He has published in \textit{IEEE Communications Letters}, \textit{European Journal of Operational Research}, \textit{International Journal of Web and Grid Services}, \textit{Knowledge-Based Systems}, \textit{IEEE Transactions on Services Computing}, \textit{Theoretical Computer Science}, and \textit{IEEE Access}.
\end{IEEEbiographynophoto}

\begin{IEEEbiographynophoto}{Stjepan Po\v{z}gaj}
is a teaching and research assistant at the University of Zagreb, Faculty of Electrical Engineering and Computing. He received his master's degree in computer science and mathematics from the University of Zagreb in 2022. His research interests include machine learning, graph neural networks and neural algorithmic reasoning. His research has been presented at the Learning on Graphs Conference and at an ICML workshop.
\end{IEEEbiographynophoto}

\begin{IEEEbiographynophoto}{Marin \v{S}ili\'{c}}
is a full professor at the University of Zagreb, Faculty of Electrical Engineering and Computing. He received his Ph.D. in Computer Science from the University of Zagreb Faculty of Electrical Engineering and Computing in 2013. His research interests span machine learning, data mining, service-oriented computing, and software engineering. He has published several papers in \textit{IEEE Transactions on Services Computing}, \textit{IEEE Transactions on Dependable and Secure Computing}, \textit{Journal of Systems and Software}, and \textit{Knowledge-Based Systems}. Also, he has published his research results at the ACM Joint European Software Engineering Conference and Symposium on the Foundations of Software Engineering and at the IEEE International Conference on Software Quality, Reliability and Security. He is a senior member of the IEEE.
\end{IEEEbiographynophoto}

\end{document}

%% file: figures/uniform_vs_ML-ranked/table_body.tex
\begin{tabular}{l c c c}
\toprule
 & \multicolumn{3}{c}{\textbf{Optimality Gap (\%)}} \\
\cmidrule(lr){2-4}
\textbf{Distribution} & \textbf{Uniform} & \textbf{ML-Ranked} & \textbf{GC} \\
\midrule
\textcolor{magenta}{unif-n30-p0.3}       & 126.37 & \textbf{13.75} & \textit{14.76} \\
unif-n50-p0.2       & 131.90 & \textbf{16.20} & \textit{16.46} \\
unif-n50-p0.8       & 144.51 & \textit{79.22} &  \textbf{2.02} \\
euc-n50-f3500       & 150.43 & \textit{37.74} & \textbf{10.61} \\
sbm-n50-b3-0.4-0.1  & 133.86 & \textit{16.29} & \textbf{16.10} \\
sw-n50-d0.08-p0.15  &  85.00 & \textit{8.07}  &  \textbf{4.96} \\
star-n50-p0.93      &  58.66 & \textit{34.59} &  \textbf{0.94} \\
\bottomrule
\end{tabular}

%% file: figures/small/table_body.tex
\begin{tabular}{l c c c c}
\toprule
 & \multicolumn{4}{c}{\textbf{Optimality Gap (\%)}} \\
\cmidrule(lr){2-5}
\textbf{Distribution} & \textbf{GC} & \textbf{GC-R} & \textbf{ML-GC} & \textbf{ML-GC-R} \\
\midrule
\textcolor{magenta}{unif-n30-p0.3}           & 14.76 & 6.78 & \textit{3.91} & \textbf{1.34} \\
unif-n50-p0.2           & 16.46 & 6.74 & \textit{4.80} & \textbf{1.48} \\
unif-n50-p0.8           &  2.02 & 0.64 & \textit{0.26} & \textbf{0.00} \\
euc-n50-f3500           & 10.61 & 5.74 & \textit{5.29} & \textbf{3.32} \\
sbm-n50-b3-0.4-0.1      & 16.10 & 7.08 & \textit{4.80} & \textbf{1.53} \\
sw-n50-d0.08-p0.15      &  4.96 & \textit{0.41} & 3.12 & \textbf{0.14} \\
star-n50-p0.93          & \textit{0.94} & \textbf{0.00} & 14.41 & \textbf{0.00} \\
\bottomrule
\end{tabular}

%% file: figures/star/table_body.tex
\begin{tabular}{l c c}
\toprule
 & \multicolumn{2}{c}{\textbf{Optimality Gap (\%)}} \\
\cmidrule(lr){2-3}
\textbf{Distribution} & \textbf{GC} & \textbf{ML-GC} \\
\midrule
star-n50-p0.93      & 0.942 & \textbf{0.032} \\
star-n50-p1.0       & 0.818 & \textbf{0.000} \\
\textcolor{darkyellow}{star-n200-p1.0}      & 0.908 & \textbf{0.328} \\
star-n500-p1.0      & 0.761 & \textbf{0.419} \\
star-n5000-p1.0     & 0.871 & \textbf{0.002} \\
star-n50000-p1.0    & 0.906 & \textbf{0.222} \\
\bottomrule
\end{tabular}

%% file: figures/small_optim/table_body.tex
\begin{tabular}{l c c}
\toprule
 & \multicolumn{2}{c}{\textbf{Optimality Gap (\%)}} \\
\cmidrule(lr){2-3}
\textbf{Distribution}& \textbf{ML-GC-R} & \textbf{0--3 step optim} \\
\midrule
\textcolor{magenta}{unif-n30-p0.3}           & 1.34 & \textcolor{blue}{0.56} \\
unif-n50-p0.2           & 1.48 & \textcolor{blue}{0.63} \\
unif-n50-p0.8           & 0.00 & 0.00 \\
euc-n50-f3500           & 3.32 & \textcolor{blue}{1.81} \\
sbm-n50-b3-0.4-0.1      & 1.53 & \textcolor{blue}{0.74} \\
sw-n50-d0.08-p0.15      & 0.14 & \textcolor{blue}{0.02} \\
star-n50-p0.93          & 0.00 & 0.00 \\
\bottomrule
\end{tabular}

%% file: figures/large/table_body.tex
\begin{tabular}{l c c c c}
\toprule
 & \multicolumn{4}{c}{\textbf{Optimality Gap (\%)}} \\
\cmidrule(lr){2-5}
\textbf{Distribution} & \textbf{GC} & \textbf{GC-R} & \textbf{ML-GC-R} & \textbf{0--3 step optim} \\
\midrule
euc-n1000-f1000         & 7.58 & \textit{4.11} & \textbf{2.11}  & \textcolor{blue}{1.63}  \\ 
sbm-n2000-b17-0.3-0.01 & 5.54 & \textit{1.71} & \textbf{0.39} & \textcolor{blue}{0.15} \\ 
sbm-n10000-b17-0.05-0.002 & 8.70 & \textit{2.56} & \textbf{0.17} & \textcolor{blue}{0.07} \\ 
unif-n200-p0.4          & 3.09 & \textit{1.40} & \textbf{0.29} & \textcolor{blue}{0.05} \\ 
unif-n500-p0.05         & 12.08 & \textit{3.95} & \textbf{0.49} & \textcolor{blue}{0.10} \\ 
unif-n2000-p0.1         & 1.73 & \textit{0.71} & \textbf{0.05}  & \textcolor{blue}{0.00} \\ 
unif-n5000-p0.1         & 0.88 & \textit{0.39} & \textbf{0.00}  & \textbf{0.00} \\ 
unif-n10000-p0.01       & 3.59 & \textit{1.08} & \textbf{0.10}  & \textcolor{blue}{0.00} \\ 
unif-n20000-p0.001      & 15.20 & \textit{3.93} & \textbf{0.27}  & \textcolor{blue}{0.17} \\ 
sw-n500-d0.05-p0.15     & 8.20 & \textit{4.01} & \textbf{1.63} & \textcolor{blue}{0.95} \\ 
sw-n800-d0.9-p0.05      & 0.31 & \textit{0.13} & \textbf{0.00} & \textbf{0.00} \\ 
sw-n1e4-d0.001-p0.15    & 21.74 & \textit{7.09} & \textbf{1.88} & \textcolor{blue}{1.79}  \\ 
\bottomrule
\end{tabular}

%% file: figures/large/numbers_table_body.tex
\begin{tabular}{l c c c c}
\toprule
 & \multicolumn{4}{c}{\textbf{Solution Size (edges)}} \\
\cmidrule(lr){2-5}
\textbf{Distribution} & \textbf{GC} & \textbf{GC-R} & \textbf{ML-GC-R} & \textbf{0--3 step optim} \\
\midrule
euc-n10000-f250      & 2052  & \textit{2038}  & \textbf{2030}  & \textcolor{blue}{2028}  \\
euc-n10000-f500     & 2049  & \textit{2039}  & \textbf{2036}  & \textcolor{blue}{2035}  \\
unif-n20000-p0.01    & 4114 & \textit{4068} & \textbf{4044}  &   \textcolor{blue}{4043} \\
sw-n50000-d0.0005-p0.05 & 10611 & \textit{10279} & \textbf{10082} & \textcolor{blue}{10064} \\
sw-n50000-d0.001-p0.05 & 10404 & \textit{10264} & \textbf{10104} & \textcolor{blue}{10102} \\
sw-n1e5-d0.0001-p0.15 & 22579 & \textit{21030} & \textbf{20175} & \textcolor{blue}{20153} \\
\cmidrule(lr){2-5}
 & \textbf{GC} & \multicolumn{2}{c}{\textbf{ML-GC}} & \textbf{0--3 step optim} \\
\cmidrule(lr){2-5}
sw-n5e5-d(2e-5)-p0.05 & 108915 & \multicolumn{2}{c}{\textbf{103533}} & \textcolor{blue}{103478} \\
sw-n1e6-d(6e-6)-p0.05 & 219847 & \multicolumn{2}{c}{\textbf{211277}} & \textcolor{blue}{211142} \\
sw-n5e6-d(12e-7)-p0.05 & 1125425 & \multicolumn{2}{c}{\textbf{1086914}} & OOM \\
\bottomrule
\end{tabular}

%% file: figures/runtimes/table_body.tex
\begin{tabular}{l c c c c}
\toprule
 & \multicolumn{4}{c}{\textbf{Runtimes (seconds)}} \\
\cmidrule(lr){2-5}
\textbf{Distribution} & \textbf{ML part} & \textbf{GC-R part} & \textbf{ML-GC-R} & \textbf{SCIP match} \\
\midrule
unif-n200-p0.4 & 0.03 & 0.01 & 0.04 & 0.18 \\
euc-n1000-f1000 & 0.31 & 0.17 & 0.48 & 9.04 \\
euc-n1000-f2000 & 0.61 & 0.33 & 0.94 & 16.08 \\
euc-n1000-f4000 & 1.18 & 0.57 & 1.75 & 61.12 \\
unif-n2000-p0.05 & 0.52 & 0.68 & 1.20 & 16.53 \\
sbm-n2000-b17-0.3-0.01 & 0.25 & 0.34 & 0.59 & 6.79 \\
sw-n2000-d0.1-p0.05 & 1.15 & 1.07 & 2.22 & 70.42 \\
unif-n5000-p0.1 & 7.76 & 15.93 & 23.69 & 3422.13  \\
\textbf{euc-n10000-f250} & 9.03 & 43.32 & 52.35 & 673.25  \\
euc-n10000-f1000 & 55.44 & 138.75 & 194.19 & OOM \\
unif-n20000-p0.02    & 27.18 & 232.61 & 259.79 & Timeout \\
\textbf{sw-n50000-d0.0005-p0.05}      & 3.85 & 183.19 & 187.04 & 289.09  \\
sw-n50000-d0.002-p0.05   & 19.10 & 481.38 & 500.48 & 2250.60  \\
\textbf{sw-n1e5-d0.0001-p0.15}      & 3.06 & 639.33 & 642.39 & 359.64  \\
\cmidrule(lr){2-5}
 & \textbf{ML part} & \textbf{GC part} & \textbf{ML-GC} & \textbf{SCIP match} \\
\cmidrule(lr){2-5}
\textbf{euc-n10000-f250} & 10.00 & 3.92 & 13.92 & 566.80  \\
\textbf{sw-n50000-d0.0005-p0.05}      & 3.97 & 1.22 & 5.19 & 169.48 \\
\textbf{sw-n1e5-d0.0001-p0.15}      & 3.18 & 0.21 & 3.39 & 220.53  \\
sw-n1e6-d(6e-6)-p0.05 & 21.83 & 5.20 & 27.03 & OOM \\
sw-n5e5-d(2e-5)-p0.05 & 17.59 & 5.06 & 22.65 & Timeout \\
\bottomrule
\end{tabular}

%% file: figures/weighted/table_body.tex
\begin{tabular}{l c c c c}
\toprule
 & \multicolumn{4}{c}{\textbf{Optimality Gap (\%)}} \\
\cmidrule(lr){2-5}
\textbf{Distribution} & \textbf{GC} & \textbf{ML-GC-w} & \textbf{GC-R} & \textbf{ML-GC-R-w} \\
\midrule
unif-n30-p0.3-w           & 12.61 & 10.89 & \textit{4.32} & \textbf{3.86} \\
unif-n50-p0.2-w           & 13.04 & 11.03 & \textit{4.65} & \textbf{4.08} \\
unif-n50-p0.8-w           & 12.78 & 11.22 & \textit{5.61} & \textbf{5.06} \\
euc-n50-f3500-w           & 13.15 & 11.55 & \textit{5.93} & \textbf{5.31} \\
sbm-n50-b3-0.4-0.1-w      & 8.84 & 6.14 & \textit{3.47} & \textbf{2.16} \\
sw-n50-d0.08-p0.15-w      & 9.05 & 6.48 & \textit{3.64} & \textbf{2.50} \\
star-n50-p0.93-w          & 6.28 & 6.99 & \textbf{1.04} & \textit{1.18} \\
unif-n1000-p0.1-w         & 12.53 & 11.22 & \textit{5.72} & \textbf{5.17} \\
sw-n1000-d0.1-p0.05-w     & 12.40 & 11.13 & \textit{5.64} & \textbf{5.07} \\
\bottomrule
\end{tabular}